\documentclass{article}

\usepackage[letterpaper,textwidth=5.8in,textheight=8.9in,centering]{geometry}
\usepackage[T1]{fontenc}
\usepackage{mathpazo}
\usepackage[scaled=0.9]{helvet}
\usepackage{xcolor}
\definecolor{accent}{HTML}{1F3A5F}
\definecolor{tint}{HTML}{F3F5F9}
\usepackage{tcolorbox}
\usepackage{fancyhdr}
\usepackage[numbers,compress,sort]{natbib}
\usepackage{titlesec}
\usepackage[font=small,labelfont=bf,labelsep=period]{caption}
\titleformat{\section}{\large\sffamily\bfseries\color{accent}}{\thesection}{0.8em}{}
\titleformat{\subsection}{\normalsize\sffamily\bfseries\color{accent}}{\thesubsection}{1em}{}
\titleformat{\subsubsection}{\normalsize\sffamily\itshape\color{accent}}{\thesubsubsection}{1em}{}
\titlespacing*{\section}{0pt}{12pt plus 3pt minus 2pt}{6pt}
\titlespacing*{\subsection}{0pt}{9pt plus 2pt minus 2pt}{4pt}
\renewenvironment{abstract}{\begin{tcolorbox}[colback=tint,colframe=accent,boxrule=0pt,leftrule=2.5pt,sharp corners,left=12pt,right=12pt,top=9pt,bottom=9pt]{\sffamily\bfseries\color{accent}Abstract}\par\smallskip\small}{\end{tcolorbox}}
\usepackage{amsmath,amssymb,amsfonts,amsthm}
\usepackage{bm}
\usepackage{booktabs}
\usepackage{multirow}
\usepackage{array}
\usepackage{graphicx}
\usepackage{xcolor}
\usepackage{microtype}
\usepackage{algorithm}
\usepackage[noend]{algpseudocode}
\usepackage{url}
\usepackage[colorlinks=true,linkcolor=accent,citecolor=accent,urlcolor=accent]{hyperref}

\newtheorem{theorem}{Theorem}
\newtheorem{proposition}{Proposition}
\newtheorem{lemma}{Lemma}
\newtheorem{corollary}{Corollary}
\theoremstyle{definition}

\theoremstyle{remark}

\newcommand{\R}{\mathbb{R}}
\newcommand{\E}{\mathbb{E}}
\newcommand{\Prob}{\mathbb{P}}
\newcommand{\tr}{\operatorname{tr}}
\newcommand{\diag}{\operatorname{diag}}
\newcommand{\Cov}{\operatorname{Cov}}
\newcommand{\SNR}{\mathrm{SNR}}
\newcommand{\Order}{\mathcal{O}}
\newcommand{\Orth}{\mathrm{O}}

\title{Parsimonious Bounded-Spectrum Diffusion for Graph Generation}

\author{%
  Guoqing Zhang\textsuperscript{1}, ~Hanyu Ouyang\textsuperscript{2}, ~Chunbo Luo\textsuperscript{2} \\
  \textsuperscript{1}North Carolina State University, \textsuperscript{2}University of Exeter \\
  \texttt{gzhang25@ncsu.edu, ho315@exeter.ac.uk, C.Luo@exeter.ac.uk}
}

\begin{document}

\thispagestyle{plain}
{\centering\parskip=0pt
{\color{accent}\rule{\linewidth}{1.6pt}}\par\vspace{10pt}
{\LARGE\sffamily\bfseries\color{accent}Parsimonious Bounded-Spectrum Diffusion\\[3pt] for Graph Generation\par}
\vspace{8pt}{\color{accent}\rule{\linewidth}{0.5pt}}\par\vspace{12pt}
{\large Guoqing Zhang\textsuperscript{1}\quad Hanyu Ouyang\textsuperscript{2}\quad Chunbo Luo\textsuperscript{2}\par}
}
\begingroup
\renewcommand{\thefootnote}{}
\footnotetext{\textsuperscript{1}North Carolina State University\quad\textsuperscript{2}University of Exeter\\
Email: \texttt{gzhang25@ncsu.edu, \{ho315,C.Luo\}@exeter.ac.uk}}
\endgroup
\vspace{10pt}

\begin{abstract}
Synthesizing realistic graphs powers critical applications across \emph{de novo} drug discovery, protein design, crystalline material synthesis, physical mesh construction, and relational network modeling, demanding global topological validity and rapid throughput.
Existing graph diffusion models confront a trilemma across dense $\Order(n^2)$ matrix noising on an $n$-vertex graph, relational transformers consuming heavy floating-point operations (FLOPs), and spectral models on unbounded adjacency spectra or the curved orthogonal group $\Orth(n)$.
We introduce \emph{Efficient Spectral Graph Diffusion} (\textbf{ESGD}), decoupling offline orthonormal eigenvector frames $\bm{U} \in \Orth(n)$ of the shifted symmetric normalized Laplacian (SNL), a traceless operator $\bm{S}$ centered by subtracting the identity from the standard SNL, from $\Order(n)$ diffusion over vertex features and bounded eigenvalues.
Coupling score networks solely via $\bm{S}_t = \bm{U}\diag(\bm{\Lambda}_t)\bm{U}^\top$ at diffusion time $t$ cancels eigenvector sign and multiplicity ambiguity, while degree normalization confines clean spectra $\bm{\Lambda}_0$ to a compact $\Order(1)$ interval aligned with a unit Gaussian prior.
We prove vertex permutation invariance, establish degree-independent spectral signal-to-noise ratio (SNR) and score Jacobian bounds, and solve the coupled degree inverse problem in closed form, predicting an exact covalent bond boundary ($\Delta_{\max}^{-1} = 0.25$) verified by a molecular phase transition.
Across eleven generic and molecular benchmarks, ESGD achieves high topological and chemical fidelity at millisecond latency and end-to-end FLOPs near direct generators, while Grassmannian subspace audits, $\Orth(n)$ Lie algebra perturbations, and iterative retraining reveal unseen eigenspace generalization, zero-shot novelty, and intrinsic planar stabilization.
\end{abstract}

\section{Introduction}
\label{sec:intro}

Generative modeling of discrete topologies underpins modern scientific discovery and engineering design, driving \emph{de novo} drug discovery and lead optimization \cite{irwin2012zinc,brown2019guacamol,polykovskiy2020molecular}, protein fold and biomolecular interaction synthesis, functional material and catalyst design, physical surface mesh generation, and social or circuit network simulation.
Across these domains, viable candidates must satisfy coupled structural constraints across scales, uniting global cyclic motifs, ring systems, or community blocks with sparse local neighborhoods and strict chemical valency rules.
Mathematically, although an undirected loopless graph $G = (\mathcal{V}, \mathcal{E})$ with vertices $\mathcal{V}$ ($n = |\mathcal{V}|$) and edges $\mathcal{E}$ is conventionally encoded by a symmetric adjacency matrix $\bm{A} \in \R^{n\times n}$, real networks exhibit two complementary forms of parsimony \cite{ma2022principles}: global connectivity and cycles are governed by a compact profile of eigenvalues and eigenvectors, whereas local neighborhoods remain sparse under maximum degree $\Delta_{\max} = \max_{1\le i\le n} d_i \ll n$ from neighbor counts $d_i = |\{j \in \mathcal{V} : A_{ij} > 0\}|$.

Practical virtual screening and structural synthesis require capturing both geometric scales at low computational cost, yet existing diffusion paradigms incur steep statistical or computational bottlenecks whenever their state spaces overlook this dual geometry.
Continuous matrix diffusion injects Gaussian noise into all $n^2$ entries of $\bm{A}$ \cite{niu2020permutation,jo2022score}, erasing sparsity during forward transport and forcing score networks to denoise $\Order(n^2)$ dense interactions.
Discrete diffusion and flow matching preserve sparsity \cite{vignac2023digress,chen2023efficient,xu2024disco,siraudin2025cometh,qin2025defog}, yet evaluate $\Order(n^2)$ graph transformers over hundreds of reverse steps at trillions of FLOPs.
Spectral diffusion targets global structure directly \cite{luo2024fast,minello2025generating}, yet faces an architectural dilemma: diffusing raw adjacency eigenvalues $\lambda_k(\bm{A})$ ($k \in \{1,\dots,n\}$) \cite{luo2024fast} suffers scale inflation governed by the spectral radius $\rho(\bm{A}) = \max_k |\lambda_k(\bm{A})| \le \Delta_{\max}$ against a unit Gaussian prior (Figure~\ref{fig:overview}a,b), whereas diffusing eigenvectors jointly \cite{minello2025generating} requires a large backbone to maintain orthogonality on $\Orth(n) = \{\bm{U} \in \R^{n\times n} : \bm{U}^\top\bm{U} = \bm{I}_n\}$ around the $n\times n$ identity $\bm{I}_n$.

These bottlenecks motivate uniting bounded spectral scale independent of vertex degree, local sparsity, and low end-to-end (E2E) cost across the complete pipeline from spectral preparation and reverse denoising to discrete graph recovery.
We realize this goal with \textbf{ESGD} around the shifted SNL $\bm{S} = -\bm{D}^{-1/2}\bm{A}\bm{D}^{-1/2}$ with diagonal degrees $\bm{D} = \diag(d_1,\dots,d_n)$, coordinating three parsimony mechanisms (Figures~\ref{fig:overview} and~\ref{fig:pipeline}):

\begin{figure}[!t]
  \centering
  \includegraphics[width=\textwidth]{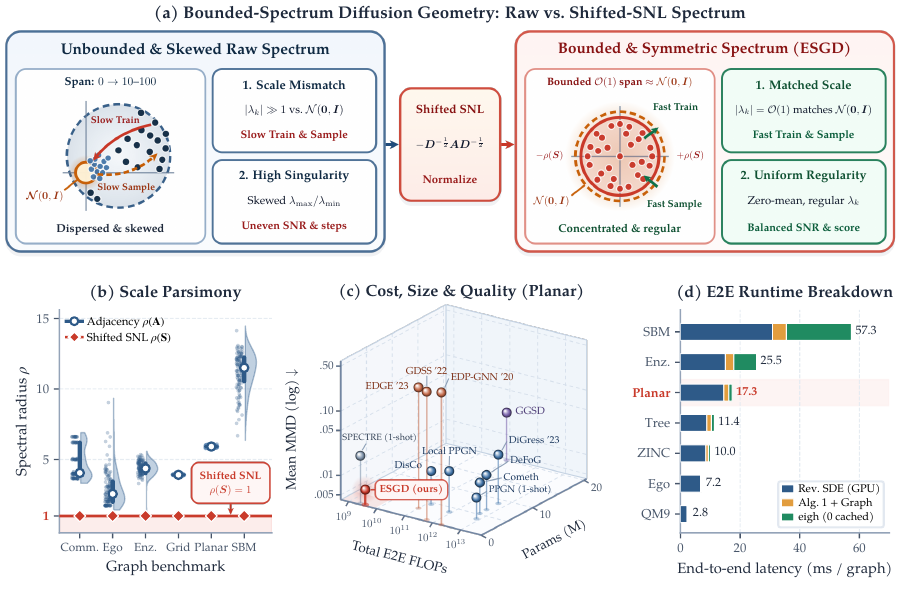}
  \caption{\textbf{Scale parsimony and E2E efficiency in ESGD.}
  \textbf{(a)} Raw spectra mismatch $\mathcal{N}(\bm{0},\bm{I}_n)$, whereas shifted SNL normalization concentrates eigenvalues in a bounded $\Order(1)$ span $\pm\rho(\bm{S})$ for balanced SNR.
  \textbf{(b)} Adjacency radii $\rho(\bm{A})$ vary widely across benchmarks, whereas $\rho(\bm{S})=1$ on nontrivial unweighted graphs ($\Order(1)$ on molecules).
  \textbf{(c)} E2E FLOPs, parameters, and mean maximum mean discrepancy (MMD) on \texttt{Planar} ($n=64$, $50$ predictor-corrector (PC) steps, $3.51\text{G}$ FLOPs including real symmetric (Hermitian) eigensolver \texttt{eigh}, $\bm{U}\diag(\bm{\Lambda}_t)\bm{U}^\top$, and Algorithm~\ref{alg:recovery}).
  \textbf{(d)} GPU and CPU latency, with cached frames removing sampling \texttt{eigh}.}
  \label{fig:overview}
\end{figure}

\begin{enumerate}
  \item \textbf{State parsimony and degeneracy immunity in $\Order(n)$ coordinates.}
  Offline decomposition $\bm{S} = \bm{U}\diag(\bm{\Lambda}_0)\bm{U}^\top$ via \texttt{eigh} caches orthonormal frames $\bm{U} \in \Orth(n)$ (bases of $\R^n$) and reduces the state at time $t \in [0, 1]$ to vertex features $\bm{X}_t \in \R^{n\times F}$ of width $F$ and ascending eigenvalues $\bm{\Lambda}_t \in \R^n$.
  Accessing $\bm{U}$ solely via $\bm{S}_t = \bm{U}\diag(\bm{\Lambda}_t)\bm{U}^\top$ cancels column sign flips and rotations inside repeated eigenspaces while eliminating eigenvector backpropagation singularities and sampling \texttt{eigh} (Figure~\ref{fig:overview}d).
  \item \textbf{Scale parsimony via symmetric degree normalization.}
  Symmetric degree normalization removes $\Delta_{\max}$ spectral inflation and centers eigenvalues within a compact $\Order(1)$ span (unit radius $\rho(\bm{S}) = 1$ on unweighted graphs and bounded $\Order(1)$ span up to maximum bond order $w_{\max}$ on covalent molecules), matching $\mathcal{N}(\bm{0}, \bm{I}_n)$ to accelerate transport and stabilize SNR.
  \item \textbf{Closed-form discrete inversion via local sparsity.}
  While degree normalization couples $\bm{A}$ with unknown degrees $\bm{D}$, bounded degree $\Delta_{\max}$ induces a strict off-diagonal gap $\Delta_{\max}^{-1}$ separating active edges $|S_{ij}|$ from absent edges, letting one threshold $\delta \in (0, \Delta_{\max}^{-1})$ on denoised $\widehat{\bm{S}}$ recover exact degrees, edges, and integer bond orders.
\end{enumerate}

Beyond efficiency, frame decoupling raises a central scientific question: \emph{do cached empirical frames restrict topological diversity, or act as generalizable geometric priors?}
Three geometric audits resolve this question. Grassmannian principal angles show accurate generation across unseen test subspaces with zero training overlap, continuous Lie algebra rotations $\exp(\sigma\bm{\Omega})\bm{U}$ on $\Orth(n)$ reveal a flat stability basin followed by a zero-shot novelty window, and iterative synthetic retraining yields monotonic novel isomorphism classes while Theorem~\ref{thm:recovery}'s recovery basin stabilizes planar mesh validity.

\paragraph{Contributions.}
\begin{itemize}
  \item \textbf{Parsimonious spectral diffusion:} We formulate ESGD, uniting $\Order(n)$ diffusion on bounded shifted SNL spectra, offline frame caching, sign and degeneracy invariant message passing, and closed-form bond recovery.
  \item \textbf{Theoretical regularity and certified inversion:} We prove vertex permutation invariance (Proposition~\ref{prop:perm}), degree-independent SNR and score Jacobian bounds (Theorems~\ref{thm:energy}--\ref{thm:lipschitz}), and exact edge and covalent bond recovery (Theorem~\ref{thm:recovery}, Corollary~\ref{cor:mol-recovery}).
  \item \textbf{Threshold phase transition and E2E efficiency:} Across eleven benchmarks, ESGD attains high topological and chemical fidelity, confirms Corollary~\ref{cor:mol-recovery}'s exact $\Delta_{\max}^{-1} = 0.25$ molecular phase boundary, and reaches millisecond latency near 1-shot FLOPs.
  \item \textbf{Mechanistic characterization of empirical frames:} Grassmannian audits, $\Orth(n)$ tangent perturbations, and iterative retraining establish unseen subspace generalization, zero-shot novelty, and intrinsic planar stabilization.
\end{itemize}

\section{Related Work}
\label{sec:related}

\paragraph{Autoregressive, variational, adversarial, and local expansion generators.}
Autoregressive generators such as Graph Recurrent Neural Network (GraphRNN) \cite{you2018graphrnn}, Graph Recurrent Attention Network (GRAN) \cite{liao2019efficient}, and Gap Encoded Edge List (GEEL) \cite{jang2024simple} construct adjacency rows or edge tokens sequentially under node orderings breaking permutation symmetry.
One-shot latent models adapt variational autoencoder (VAE) and generative adversarial network (GAN) designs, including GraphVAE \cite{simonovsky2018graphvae} and MolGAN \cite{decao2018molgan}, facing superlinear matching costs or mode collapse, while iterative local expansion via Local Provably Powerful Graph Network (Local PPGN) coarsening stages \cite{bergmeister2024efficient} incurs multistage schedules and high step FLOPs.

\paragraph{Continuous matrix and discrete categorical diffusion.}
Score-based stochastic differential equations (SDEs) and flow matching \cite{ho2020denoising,song2021ddim,song2021score,rombach2022high,lipman2023flow,liu2023flow} drive two equivariant graph diffusion families.
Continuous diffusion models, including Edgewise Dense Prediction Graph Neural Network (EDP-GNN) \cite{niu2020permutation}, Graph Diffusion via the System of SDEs (GDSS) \cite{jo2022score}, Wavelet Score-Based Generative Model (WSGM) \cite{guth2022wavelet}, and Hyperbolic Graph Diffusion Model (HGDM) \cite{wen2024hyperbolic}, perturb dense $\Order(n^2)$ adjacency tensors or continuous embeddings and blur sparse graph boundaries.
Discrete diffusion and flow models, including DiGress \cite{vignac2023digress}, EDGE \cite{chen2023efficient}, CatFlow \cite{eijkelboom2024variational}, DisCo \cite{xu2024disco}, Cometh \cite{siraudin2025cometh}, and DeFoG \cite{qin2025defog}, preserve edge sparsity along Markov trajectories yet evaluate $\Order(n^2)$ attention over hundreds of steps at heavy FLOPs.

\paragraph{Spectral graph generation.}
SPECTRE \cite{martinkus2022spectre} conditions a one-shot GAN on dominant Laplacian eigenmodes, inheriting adversarial fragility.
Graph Spectral Diffusion Model (GSDM) \cite{luo2024fast} decomposes raw adjacency $\bm{A} = \bm{U}\diag(\bm{\Lambda})\bm{U}^\top$ and diffuses adjacency eigenvalues inside empirical frames. While direct multiplication reconstructs $\widehat{\bm{A}}$ without degree inversion, raw spectra suffer $\Delta_{\max}$ scale inflation against $\mathcal{N}(\bm{0}, \bm{I}_n)$ and lack a certified sparse edge gap.
Generating Graphs via Spectral Diffusion (GGSD) \cite{minello2025generating} diffuses normalized eigenvectors and eigenvalues jointly, requiring a large backbone to preserve orthogonality on $\Orth(n)$.
ESGD normalizes spectra to a bounded $\Order(1)$ support in $\Order(n)$ coordinates and solves the coupled degree and adjacency inverse problem analytically.

\section{Preliminaries: Shifted SNL and Scale Parsimony}
\label{sec:prelim}

For an undirected loopless unweighted graph $G = (\mathcal{V}, \mathcal{E})$ with binary adjacency $\bm{A} \in \{0,1\}^{n\times n}$ and diagonal degrees $\bm{D} = \diag(d_1, \dots, d_n)$ ($d_i = \sum_{j=1}^n A_{ij} > 0$, extended to padding vertices and covalent bonds in Section~\ref{sec:method-mol}), the standard SNL $\bm{L}$ and shifted SNL $\bm{S}$ satisfy
\begin{equation}
\label{eq:shifted-snl}
\bm{L} = \bm{I}_n - \bm{D}^{-1/2}\bm{A}\bm{D}^{-1/2},
\qquad
\bm{S} := \bm{L} - \bm{I}_n = -\bm{D}^{-1/2}\bm{A}\bm{D}^{-1/2}.
\end{equation}
Zero diagonals ($S_{ii} = 0$) enforce zero trace $\tr(\bm{S}) = \sum_{i=1}^n S_{ii} = 0$ and center spectra at zero: whereas $\lambda_k(\bm{A}) \in [-\Delta_{\max}, \Delta_{\max}]$, normalization confines $\lambda_k(\bm{L}) \in [0, 2]$ and $\lambda_k(\bm{S}) \in [-1, 1]$ with $\rho(\bm{S}) = 1$ for $|\mathcal{E}| \ge 1$ (Figure~\ref{fig:overview}b).

This symmetric $\Order(1)$ support aligns with a variance-preserving (VP) SDE \cite{song2021score}: evolving $\bm{z}_0 \in \R^m$ of dimension $m$ over $t \in [0, 1]$ under linear rate $\beta(t) = \beta_{\min} + t(\beta_{\max} - \beta_{\min})$ ($0 < \beta_{\min} < \beta_{\max}$) gives $\bm{z}_t \mid \bm{z}_0 \sim \mathcal{N}(\sqrt{\bar{\alpha}_t}\bm{z}_0, \sigma_t^2\bm{I}_m)$ with $\bar{\alpha}_t = \exp(-\int_0^t \beta(s)\,\mathrm{d}s)$ and $\sigma_t = \sqrt{1 - \bar{\alpha}_t}$, regularizing the reverse score $\nabla_{\bm{z}_t}\log p_t(\bm{z}_t)$ of marginal density $p_t$ across diverse degrees.

\section{Methodology: Parsimonious Spectral Diffusion}
\label{sec:method}

\begin{figure}[!t]
  \centering
  \includegraphics[width=\textwidth]{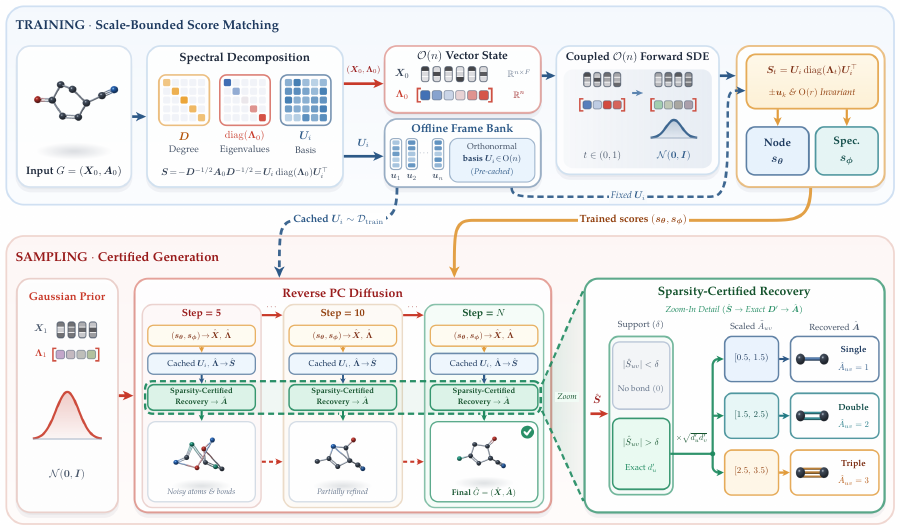}
  \caption{\textbf{ESGD training and sampling pipeline.}
  \textbf{Top (Training):} Offline \texttt{eigh} caches frames $\bm{U}_i \in \Orth(n)$ and diffuses $\Order(n)$ states $(\bm{X}_t, \bm{\Lambda}_t)$ coupled via $\bm{S}_t = \bm{U}_i\diag(\bm{\Lambda}_t)\bm{U}_i^\top$.
  \textbf{Bottom (Sampling):} Drawing $\bm{U}_i \sim \mathcal{D}_{\mathrm{train}}$, reverse PC diffusion refines $(\widehat{\bm{X}}, \widehat{\bm{\Lambda}})$ ($5 \to 10 \to N$, intermediate steps illustrative), and thresholding $|\widehat{S}_{uv}| \gtrless \delta$ with $\sqrt{d'_u d'_v}$ scaling recovers $\widehat{\bm{A}} \in \{0,1,2,3\}^{n\times n}$.}
  \label{fig:pipeline}
\end{figure}

Given training set $\mathcal{D}_{\mathrm{train}} = \{G_i = (\bm{X}_{0,i}, \bm{A}_{0,i})\}_{i=1}^M$ of $M$ graphs padded to capacity $N$, ESGD decomposes $\bm{S}_i = \bm{U}_i \diag(\bm{\Lambda}_{0,i})\bm{U}_i^\top$ via \texttt{eigh} into orthonormal frames $\bm{U}_i = [\bm{u}_{i,1}, \dots, \bm{u}_{i,N}] \in \Orth(N)$ and ascending eigenvalues $\bm{\Lambda}_{0,i} \in \R^N$ (Figure~\ref{fig:pipeline}), uniting frame decoupling (Section~\ref{sec:method-param}), score matching (Section~\ref{sec:method-train}), and bond recovery (Section~\ref{sec:method-mol}).

\subsection{Contextual Frame Decoupling and Spectral Invariances}
\label{sec:method-param}

Within each trajectory, ESGD fixes an empirical frame $\bm{U}$ and diffuses $(\bm{X}_t, \bm{\Lambda}_t) \in \R^{N\times F} \times \R^N$ under active mask $\bm{f}_i \in \{0, 1\}^N$ ($f_{i,v} = 1$ on $n \le N$ active vertices, $0$ on padding).
Sampling draws $(\bm{U}_i, \bm{f}_i) \sim \mathcal{D}_{\mathrm{train}}$ uniformly to denoise $(\widehat{\bm{X}}_0, \widehat{\bm{\Lambda}}_0)$, so caching $\{\bm{U}_i\}_{i=1}^M$ removes sampling \texttt{eigh}.

\paragraph{Invariance to eigenvalue degeneracy and eigenvector sign.}
Symmetric meshes and cyclic molecules often exhibit eigenvalue degeneracy (repeated eigenvalues spanning a subspace invariant to orthogonal rotation) alongside column sign freedom $\pm\bm{u}_k$.
Offline \texttt{eigh} avoids differentiating through gap singularities $1/(\lambda_k - \lambda_\ell)$, while accessing $\bm{U}$ solely via $\bm{S}_t = \bm{U}\diag(\bm{\Lambda}_t)\bm{U}^\top = \sum_{k} \lambda_{t,k}\bm{u}_k\bm{u}_k^\top$ cancels sign flips $\bm{u}_k \mapsto -\bm{u}_k$ and leaves any rotated basis $\bm{U}_E\bm{R}$ ($\bm{R} \in \Orth(r)$) of an $r$-dimensional $\lambda$-eigenspace $\bm{U}_E \in \R^{N\times r}$ invariant as $\lambda\bm{U}_E\bm{U}_E^\top$.

\subsection{Coupled Score Matching with Operator Message Passing}
\label{sec:method-train}

ESGD perturbs $(\bm{X}_t, \bm{\Lambda}_t)$ under independent VP SDE schedules $(\beta_X(t), \beta_\Lambda(t))$, masking $N - n$ interior padding zeros while retaining the $\lfloor n/2 \rfloor$ extreme eigenvalue pairs (Appendix~\ref{app:arch}).
Reconstructing $\bm{S}_t = \bm{U}\diag(\bm{\Lambda}_t)\bm{U}^\top$ propagates features across $L$ dense graph convolutional network (GCN) layers \cite{kipf2017semi} of width $H$ ($\ell \in \{0, \dots, L-1\}$) with weights $\bm{W}^{(\ell)}$, biases $\bm{b}^{(\ell)}$, and unit vector $\bm{1}_N \in \R^N$:
\begin{equation}
\label{eq:gcn-prop}
\bm{H}^{(\ell+1)} = \tanh\!\big(\bm{S}_t \bm{H}^{(\ell)}\bm{W}^{(\ell)} + \bm{1}_N(\bm{b}^{(\ell)})^\top\big),
\qquad \bm{H}^{(0)} = \bm{X}_t.
\end{equation}
Vertexwise multilayer perceptron (MLP) readouts over $[\bm{X}_t, \bm{H}^{(1)}, \dots, \bm{H}^{(L)}]$ yield masked embeddings $\bm{Y}_X, \bm{Y}_\Lambda \in \R^{N\times F}$: vertex score network $\bm{s}_{\bm{\theta}}(\bm{X}_t, \bm{S}_t, t)$ outputs $-\sigma_{X,t}^{-1}\bm{Y}_X$ equivariantly, while spectral score network $\bm{s}_{\bm{\phi}}(\bm{X}_t, \bm{S}_t, \bm{\Lambda}_t, t)$ pools $\bm{Y}_\Lambda$ over active vertices and concatenates $\bm{\Lambda}_t$ through an MLP under joint denoising score matching \cite{song2021score,jo2022score} (Appendix~\ref{app:arch}).

\begin{algorithm}[!t]
\caption{Closed-Form Degree and Adjacency Recovery from $\widehat{\bm{S}}$}
\label{alg:recovery}
\footnotesize
\begin{algorithmic}[1]
\Require Symmetrized traceless $\widehat{\bm{S}}$ from $\bm{U}\diag(\widehat{\bm{\Lambda}}_0)\bm{U}^\top$ on $n$ active vertices, threshold $\delta > 0$, mode $\in \{\text{generic}, \text{molecular}\}$.
\Ensure Recovered degree matrix $\bm{D}'$ and discrete adjacency matrix $\widehat{\bm{A}} \in \{0, \dots, w_{\max}\}^{n\times n}$.
\State \textbf{Support \& degrees:} With indicator $\mathbf{1}[\cdot]$, set $\widehat{B}_{ij} \leftarrow \mathbf{1}[|\widehat{S}_{ij}| > \delta]$ ($i \neq j$, $\widehat{B}_{ii} \leftarrow 0$), $d'_i \leftarrow \sum_{j=1}^n \widehat{B}_{ij}$, and $\bm{D}' \leftarrow \diag(\bm{d}')$.
\State \textbf{Scale inversion:} Compute continuous weights $\widetilde{A}_{ij} \leftarrow -\widehat{S}_{ij}\sqrt{d'_i d'_j}\,\widehat{B}_{ij}$ for all $1 \le i, j \le n$.
\State \textbf{Quantization:} Set $\widehat{A}_{ij} \leftarrow \mathbf{1}[\widetilde{A}_{ij} \ge 0.5]$ (\emph{generic}) or quantize $\widetilde{A}_{ij}$ at $\{0.5, 1.5, 2.5\}$ into $\{0, 1, 2, 3\}$ (\emph{molecular}), and \Return $\bm{D}', \widehat{\bm{A}}$.
\end{algorithmic}
\end{algorithm}

\subsection{Unified Formulation for Molecular Graphs}
\label{sec:method-mol}

Kekulization converts aromatic rings into alternating single and double bonds, encoding covalent molecules via one-hot atom features $\bm{X}_0 \in \{0,1\}^{N\times F}$ and integer bond orders $\bm{A}_0 \in \{0, 1, 2, 3\}^{N\times N}$ ($w_{\max} = 3$).
Extending Equation~\ref{eq:shifted-snl} to multi-bond graphs contrasts weighted valency $\tilde{d}_i = \sum_{j=1}^N (\bm{A}_0)_{ij}$ against unweighted neighbor degree $d_i = |\{j : (\bm{A}_0)_{ij} > 0\}|$: normalizing by $\tilde{d}_i$ compresses spectra to $[-1, 1]$ yet entangles bond multiplicity with valency, obstructing closed-form inversion.
Normalizing by unweighted $d_i$ ($D_{ii}^{-1/2} = 0$ on isolated padding atoms) keeps $|\lambda_k(\bm{S})| \le w_{\max}$ at a degree-independent $\Order(1)$ scale (Corollary~\ref{cor:mol-recovery}) while letting Algorithm~\ref{alg:recovery} recover $d'_i = d_i$ from $|\widehat{S}_{ij}| > \delta$ and rescale by $\sqrt{d'_i d'_j}$ to restore $\{1, 2, 3\}$ bonds analytically.

\section{Theoretical Foundations of Spectral Parsimony}
\label{sec:theory}

We connect ESGD to permutation symmetry, score regularity, and discrete inversion (Appendix~\ref{app:proofs}).

\begin{proposition}[Vertex permutation invariance]
\label{prop:perm}
For an $n$-vertex positive-degree graph $G = (\bm{X}_0, \bm{A}_0)$ and permutation matrix $\bm{P} \in \{0,1\}^{n\times n}$ ($\bm{P}^\top\bm{P} = \bm{I}_n$) giving $(\bm{X}'_0, \bm{A}'_0) = (\bm{P}\bm{X}_0, \bm{P}\bm{A}_0\bm{P}^\top)$, we have $\bm{S}' = \bm{P}\bm{S}\bm{P}^\top$, $\bm{P}$-equivariance of Equation~\ref{eq:gcn-prop}, $(\bm{X}'_t, \bm{\Lambda}'_t) \stackrel{d}{=} (\bm{P}\bm{X}_t, \bm{\Lambda}_t)$ in distribution ($\stackrel{d}{=}$), and $\widehat{\bm{A}}' \stackrel{d}{=} \bm{P}\widehat{\bm{A}}\bm{P}^\top$ via Algorithm~\ref{alg:recovery}.
\end{proposition}

Next, we compare shifted SNL spectra against raw adjacency spectra \cite{luo2024fast} across $\bm{z}_t = \sqrt{\bar{\alpha}_t}\bm{z}_0 + \sigma_t\bm{\varepsilon}$ ($\bm{\varepsilon} \sim \mathcal{N}(\bm{0}, \bm{I}_n)$) with channel SNR factor $\gamma_t := \bar{\alpha}_t / \sigma_t^2$.

\begin{theorem}[Spectral energy and information bound]
\label{thm:energy}
Let $\bm{z}_0 \in \R^n$ denote the spectrum of $\bm{S}$ or $\bm{A}$ on a connected unweighted graph of maximum degree $\Delta_{\max}$ and covariance $\bm{\Sigma}_0 = \Cov(\bm{z}_0)$.
Because $\|\bm{z}_0\|_2^2 = \tr(\bm{S}^2) \le n$ for $\bm{S}$ versus $2|\mathcal{E}| \le n\Delta_{\max}$ for $\bm{A}$, $\SNR(t) := \gamma_t \|\bm{z}_0\|_2^2 / n$ and mutual information $I(\bm{z}_0, \bm{z}_t)$ scale as $\Order(n)$ for $\bm{S}$ versus $\Order(n\Delta_{\max})$ for $\bm{A}$:
\begin{equation}
\label{eq:snr-mi}
\SNR_{\bm{S}}(t) \le \gamma_t \enspace\text{vs.}\enspace \SNR_{\bm{A}}(t) \le \Delta_{\max}\gamma_t,
\qquad
I(\bm{z}_0, \bm{z}_t) \le \tfrac{1}{2}\log\det(\bm{I}_n + \gamma_t\bm{\Sigma}_0) \le \tfrac{1}{2}\gamma_t\,\E\|\bm{z}_0\|_2^2.
\end{equation}
\end{theorem}

Removing $\Delta_{\max}$ from spectral energy lets one schedule $\beta(t)$ mix uniformly toward $\mathcal{N}(\bm{0}, \bm{I}_n)$ across arbitrary degrees.
Bounded spectral support also regularizes the marginal score $\bm{s}(\bm{x}, t) = \nabla_{\bm{x}}\log p_t(\bm{x})$, as Tweedie's identity \cite{efron2011tweedie} links its Jacobian to $\Cov(\bm{z}_0 \mid \bm{z}_t = \bm{x})$ and Popoviciu's inequality \cite{popoviciu1935equations} bounds directional variance by one quarter of squared support diameter.

\begin{theorem}[Score Jacobian regularity bound]
\label{thm:lipschitz}
For $\bm{z}_0$ supported on $\mathcal{X}_\bullet \subset \R^n$ with Euclidean diameter $D_\bullet = \sup_{\bm{x},\bm{y}\in\mathcal{X}_\bullet}\|\bm{x}-\bm{y}\|_2$, the spectral operator norm $\|\cdot\|_{\mathrm{op}}$ of the score Jacobian satisfies
\begin{equation}
\label{eq:score-lip}
\|\nabla_{\bm{x}}\bm{s}(\bm{x}, t)\|_{\mathrm{op}}
\le \sigma_t^{-2} + \frac{\bar{\alpha}_t D_\bullet^2}{4\sigma_t^4}
\enspace\Longrightarrow\enspace
\sigma_t^{-2} + \frac{\bar{\alpha}_t n}{\sigma_t^4}\enspace (\bullet=\bm{S})
\quad\text{vs.}\quad
\sigma_t^{-2} + \frac{\bar{\alpha}_t n\Delta_{\max}}{\sigma_t^4}\enspace (\bullet=\bm{A}).
\end{equation}
\end{theorem}

Eliminating $\Delta_{\max}$ from Equation~\ref{eq:score-lip} yields smoother score fields amenable to compact networks, while local sparsity certifies exact discrete recovery from $\widehat{\bm{S}} = \bm{S} + \bm{E}$ under entrywise maximum error $\|\bm{E}\|_{\max} = \max_{1\le i,j\le n}|E_{ij}|$.

\begin{theorem}[Exact discrete recovery via local sparsity]
\label{thm:recovery}
On any connected unweighted loopless graph of maximum degree $\Delta_{\max}$, every off-diagonal entry of $\bm{S}$ lies in $\{0\} \cup [\Delta_{\max}^{-1}, 1]$, and whenever $\|\widehat{\bm{S}} - \bm{S}\|_{\max} < \varepsilon < (2\Delta_{\max})^{-1}$, Algorithm~\ref{alg:recovery} with any $\delta \in (\varepsilon, \Delta_{\max}^{-1} - \varepsilon)$ recovers $\bm{D}$ and $\bm{A}$ exactly.
\end{theorem}

\begin{corollary}[Exact molecular bond recovery]
\label{cor:mol-recovery}
On a loopless molecular graph with bond orders $A_{ij} \in \{0, \dots, w_{\max}\}$ ($w_{\max}=3$), unweighted degrees $d_i = |\{j: A_{ij}>0\}| \le \Delta_{\max}$, and shifted SNL $\bm{S}$ ($S_{ij}=0$ on isolated padding atoms), (i) $|\lambda_k(\bm{S})| \le w_{\max}$, (ii) $|S_{ij}| \ge \Delta_{\max}^{-1}$ on every bond $(i,j)\in\mathcal{E}$, and (iii) whenever $\|\widehat{\bm{S}} - \bm{S}\|_{\max} < \varepsilon < (2\Delta_{\max})^{-1}$, Algorithm~\ref{alg:recovery} with $\delta \in (\varepsilon, \Delta_{\max}^{-1}-\varepsilon)$ recovers $\bm{D}$ identically and ensures $|\widetilde{A}_{ij} - A_{ij}| = |E_{ij}|\sqrt{d_i d_j} < \varepsilon\Delta_{\max} < \frac{1}{2}$, restoring $\{0, 1, 2, 3\}$ bond orders exactly.
\end{corollary}

\section{Experiments}
\label{sec:exp}

We evaluate generic fidelity (Section~\ref{sec:exp-generic}), molecular generation and Corollary~\ref{cor:mol-recovery} phase boundary (Section~\ref{sec:exp-mol}), E2E efficiency (Section~\ref{sec:exp-eff}), and empirical frame geometry (Section~\ref{sec:exp-ablation}).

\subsection{Generic Graph Generation}
\label{sec:exp-generic}

Our first experiment benchmarks unconditional generic graph generation to test Theorems~\ref{thm:energy}--\ref{thm:recovery} across diverse degree regimes and cyclic topologies, verifying joint recovery of local sparsity and global structure.
We train coupled score networks under standard splits across seven suites spanning communities (\texttt{Community-small}, stochastic block model (\texttt{SBM})), proteins (\texttt{Enzymes}), social networks (\texttt{Ego-small}), and geometric graphs (\texttt{Grid}, \texttt{Planar}, \texttt{Tree}). Sampling draws cached frames uniformly, runs reverse PC denoising with Algorithm~\ref{alg:recovery} ($\delta = 0.10$), and evaluates degree, clustering, orbit, and spectral MMD under earth mover's distance (EMD) and total variation (TV) kernels (Appendix~\ref{app:arch}).

\begin{table}[!t]
\caption{\textbf{Generic graph generation under Gaussian EMD MMD $\downarrow$ \cite{jo2022score}.} $^\ast$Evaluated from official code, with remaining baselines from \cite{jo2022score,wen2024hyperbolic,eijkelboom2024variational}. Best in \textbf{bold}, second \underline{underlined}.}
\label{tab:generic1}
\centering
\scriptsize
\setlength{\tabcolsep}{2.3pt}
\resizebox{\ifdim\width>\linewidth\linewidth\else\width\fi}{!}{%
\begin{tabular}{lcccccccccccccccc}
\toprule
 & \multicolumn{4}{c}{Community-small ($12 \le n \le 20$)} & \multicolumn{4}{c}{Enzymes ($10 \le n \le 125$)} & \multicolumn{4}{c}{Grid ($100 \le n \le 361$)} & \multicolumn{4}{c}{Ego-small ($4 \le n \le 18$)} \\
\cmidrule(lr){2-5}\cmidrule(lr){6-9}\cmidrule(lr){10-13}\cmidrule(lr){14-17}
Method & Deg. & Clus. & Orbit & Avg. & Deg. & Clus. & Orbit & Avg. & Deg. & Clus. & Orbit & Avg. & Deg. & Clus. & Orbit & Avg. \\
\midrule
WSGM & 0.039 & 0.084 & 0.009 & 0.044 & 0.034 & 0.097 & 0.013 & 0.048 & 0.083 & 0.006 & 0.065 & \underline{0.051} & -- & -- & -- & -- \\
GDSS & 0.045 & 0.086 & 0.007 & 0.046 & \underline{0.026} & 0.102 & \underline{0.009} & 0.046 & 0.111 & 0.005 & 0.070 & 0.062 & 0.021 & 0.024 & 0.007 & 0.017 \\
HGDM & \underline{0.014} & 0.050 & 0.005 & 0.024 & 0.045 & \underline{0.049} & \textbf{0.003} & \underline{0.032} & 0.137 & \underline{0.004} & \underline{0.048} & 0.063 & 0.015 & \underline{0.023} & \underline{0.003} & \underline{0.014} \\
GSDM$^\ast$ & 0.016 & \underline{0.027} & \underline{0.004} & \underline{0.020} & 0.098 & 0.091 & 0.085 & 0.091 & \underline{0.001} & \textbf{0.000} & \textbf{0.000} & \textbf{0.000} & 0.027 & 0.034 & 0.004 & 0.023 \\
CatFlow & 0.018 & 0.086 & 0.007 & 0.037 & -- & -- & -- & -- & -- & -- & -- & -- & \underline{0.013} & 0.024 & 0.008 & 0.015 \\
GGSD$^\ast$ & 0.027 & 0.082 & 0.011 & 0.040 & -- & -- & -- & -- & -- & -- & -- & -- & -- & -- & -- & -- \\
\midrule
\textbf{ESGD (ours)} & \textbf{0.005} & \textbf{0.006} & \textbf{0.000} & \textbf{0.004} & \textbf{0.005} & \textbf{0.026} & \textbf{0.003} & \textbf{0.011} & \textbf{0.000} & \textbf{0.000} & \textbf{0.000} & \textbf{0.000} & \textbf{0.005} & \textbf{0.021} & \textbf{0.002} & \textbf{0.009} \\
\bottomrule
\end{tabular}}
\end{table}

\begin{table}[!t]
\caption{\textbf{Generic graph generation on Planar, SBM, and Tree under Gaussian TV MMD $\downarrow$ \cite{bergmeister2024efficient,xu2024disco,siraudin2025cometh,qin2025defog}.} $^\ast$Evaluated from official code, with extended baselines and standard deviations in Appendix~\ref{app:extended}.}
\label{tab:generic2}
\centering
\scriptsize
\setlength{\tabcolsep}{3.0pt}
\resizebox{\ifdim\width>\linewidth\linewidth\else\width\fi}{!}{%
\begin{tabular}{lcccccccccccc}
\toprule
 & \multicolumn{4}{c}{Planar ($n = 64$)} & \multicolumn{4}{c}{SBM ($44 \le n \le 187$)} & \multicolumn{4}{c}{Tree ($n = 64$)} \\
\cmidrule(lr){2-5}\cmidrule(lr){6-9}\cmidrule(lr){10-13}
Method & Deg. & Clus. & Orbit & Spec. & Deg. & Clus. & Orbit & Spec. & Deg. & Clus. & Orbit & Spec. \\
\midrule
SPECTRE & 0.0005 & 0.0785 & 0.0012 & 0.0112 & 0.0015 & 0.0521 & \underline{0.0412} & 0.0056 & -- & -- & -- & -- \\
DiGress & 0.0007 & 0.0780 & 0.0079 & 0.0098 & 0.0018 & 0.0485 & 0.0415 & 0.0045 & 0.2678 & 0.0428 & \underline{0.0097} & 0.0123 \\
DisCo & \underline{0.0002} & 0.0403 & 0.0009 & -- & \underline{0.0006} & \underline{0.0266} & 0.0510 & -- & -- & -- & -- & -- \\
Cometh & 0.0006 & 0.0434 & 0.0016 & \underline{0.0049} & 0.0020 & 0.0498 & \textbf{0.0383} & \textbf{0.0024} & -- & -- & -- & -- \\
DeFoG & 0.0005 & 0.0501 & \underline{0.0006} & 0.0072 & \underline{0.0006} & 0.0517 & 0.0556 & 0.0054 & 0.0002 & \textbf{0.0000} & \textbf{0.0000} & 0.0108 \\
Local PPGN (1-shot) & 0.0003 & \underline{0.0245} & \underline{0.0006} & 0.0104 & 0.0141 & 0.0528 & 0.0809 & 0.0071 & 0.0004 & \textbf{0.0000} & \textbf{0.0000} & \textbf{0.0080} \\
Local PPGN & 0.0005 & 0.0626 & 0.0017 & 0.0075 & 0.0119 & 0.0517 & 0.0669 & 0.0067 & \underline{0.0001} & \textbf{0.0000} & \textbf{0.0000} & 0.0117 \\
GGSD$^\ast$ & 0.0024 & 0.0807 & 0.0048 & \textbf{0.0048} & 0.0041 & 0.0431 & 0.0730 & 0.0090 & -- & -- & -- & -- \\
\midrule
\textbf{ESGD (ours)} & \textbf{0.0001} & \textbf{0.0228} & \textbf{0.0002} & 0.0057 & \textbf{0.0005} & \textbf{0.0027} & 0.0462 & \underline{0.0039} & \textbf{0.0000} & \underline{0.0001} & \textbf{0.0000} & \underline{0.0081} \\
\bottomrule
\end{tabular}}
\end{table}

Tables~\ref{tab:generic1} and~\ref{tab:generic2} demonstrate top degree fidelity across all seven benchmarks, lowest average MMD on every EMD suite, and leading clustering accuracy across diverse structural regimes.
Examining performance patterns across degree regimes directly corroborates Theorem~\ref{thm:energy}, Theorem~\ref{thm:lipschitz}, and Figure~\ref{fig:overview}b: ESGD's largest gains over raw adjacency diffusion (GSDM) and joint spectral diffusion (GGSD) emerge on datasets with wide degree dispersion (\texttt{Community-small}, \texttt{Enzymes}, \texttt{SBM}) susceptible to unnormalized spectral skew, while regular lattices (\texttt{Grid}) achieve exact topological reconstruction.

\subsection{Molecular Generation and Threshold Boundary Verification}
\label{sec:exp-mol}

Our second experiment pairs unconditional covalent molecule generation with a recovery threshold sweep to test Corollary~\ref{cor:mol-recovery}, assessing unweighted degree normalization across integer bonds and the theoretical boundary $\Delta_{\max}^{-1} = 0.25$.
We kekulize molecules into atom features and unweighted shifted SNL operators, sweep $\delta$ across $\Delta_{\max}^{-1} = 0.25$ on QM9 \cite{ramakrishnan2014quantum} and ZINC250k \cite{irwin2012zinc} for noiseless inversion and sampling, and generate $10{,}000$ molecules per model on GuacaMol \cite{brown2019guacamol} and Molecular Sets (MOSES) \cite{polykovskiy2020molecular} under validity, valid and unique (V.U.), valid, unique, and novel (V.U.N.), Fr\'echet ChemNet distance (FCD) \cite{preuer2018frechet}, neighborhood subgraph pairwise distance kernel (NSPDK) MMD \cite{costa2010fast}, Kullback--Leibler (KL) divergence, and nearest neighbor similarity (SNN) (Table~\ref{tab:molecules}, Appendix~\ref{app:extended}).

\begin{table}[!t]
\caption{\textbf{Molecular generation across four benchmarks.} \emph{Left:} QM9 and ZINC250k threshold study across $\Delta_{\max}^{-1}=0.25$. \emph{Right:} GuacaMol and MOSES suites (\% except FCD and SNN).}
\label{tab:molecules}
\centering
\resizebox{\textwidth}{!}{%
\scriptsize
\setlength{\tabcolsep}{2.1pt}
\begin{tabular}{lcccccc@{\hspace{6pt}}lccccc@{\hspace{5pt}}cccc}
\toprule
\multicolumn{7}{c}{\textbf{QM9 \& ZINC250k (Corollary~\ref{cor:mol-recovery} Threshold Study)}} & \multicolumn{10}{c}{\textbf{GuacaMol \& MOSES Suites}} \\
\cmidrule(r){1-7}\cmidrule(l){8-17}
 & Val.\ w/o$\uparrow$ & Val.$\uparrow$ & Uniq.$\uparrow$ & Nov.$\uparrow$ & FCD$\downarrow$ & NSPDK$\downarrow$ & & \multicolumn{5}{c}{GuacaMol} & \multicolumn{4}{c}{MOSES} \\
\cmidrule(lr){9-13}\cmidrule(l){14-17}
Setting & (\%) & (\%) & (\%) & (\%) & & & Method & Val.$\uparrow$ & V.U.$\uparrow$ & V.U.N.$\uparrow$ & KL$\uparrow$ & FCD$\uparrow$ & Val.$\uparrow$ & Nov.$\uparrow$ & FCD$\downarrow$ & SNN$\uparrow$ \\
\midrule
QM9 ($\delta=0.20$) & 97.47 & \textbf{100.0} & \textbf{96.85} & \textbf{60.07} & \textbf{1.556} & \textbf{0.0029} & DiGress & 85.2 & 85.2 & 85.1 & 92.9 & 68.0 & 85.7 & 95.0 & \textbf{1.19} & 0.52 \\
QM9 ($\delta=0.24$) & 97.89 & \textbf{100.0} & 96.65 & 59.98 & 1.565 & -- & DisCo & 86.6 & 86.6 & 86.5 & 92.6 & 59.7 & 88.3 & \textbf{97.7} & 1.44 & 0.50 \\
QM9 ($\delta=0.30$) & \textbf{98.49} & \textbf{100.0} & 94.61 & 59.64 & 1.671 & 0.0040 & Cometh & 98.9 & 98.9 & 97.6 & 96.7 & 72.7 & 90.5 & 92.6 & \underline{1.27} & 0.54 \\
\cmidrule(r){1-7}
ZINC250k ($\delta=0.30$) & \textbf{98.74} & \textbf{100.0} & \textbf{99.68} & \textbf{100.0} & \textbf{8.781} & \textbf{0.0112} & DeFoG & \underline{99.0} & \underline{99.0} & \underline{97.9} & \underline{97.7} & \underline{73.8} & \underline{92.8} & 92.1 & 1.95 & \underline{0.55} \\
GDSS (ZINC250k) & 97.00 & 100.0 & 99.64 & 100.0 & 14.66 & 0.0195 & \textbf{ESGD} & \textbf{99.1} & \textbf{99.1} & \textbf{98.3} & \textbf{98.0} & \textbf{76.9} & \textbf{94.6} & \underline{93.4} & 1.92 & \textbf{0.58} \\
\bottomrule
\end{tabular}%
}
\end{table}

Spectral audits on QM9 and ZINC250k confirm Corollary~\ref{cor:mol-recovery}'s structural premises: shifted SNL spectra stay bounded by maximum bond order, exact inversion holds under degeneracy and sign flips, and tetrahedral heavy atoms fix the exact bond boundary $\Delta_{\max}^{-1} = 0.25$ (Figure~\ref{fig:climax}a).
Thresholds $\delta \in (0, 0.25)$ give exact noiseless recovery, whereas exceeding $\Delta_{\max}^{-1}$ prunes weak single bonds adjacent to branched carbons. During QM9 sampling, operating inside $(0, 0.25)$ preserves branched motifs and improves FCD, NSPDK fidelity, and uniqueness (Table~\ref{tab:molecules}, left).
On GuacaMol and MOSES, ESGD attains leading validity, top GuacaMol V.U.N.\ and KL scores, and top MOSES SNN.

\subsection{Computational Complexity and Sampling Latency}
\label{sec:exp-eff}

\begin{table}[!t]
\caption{\textbf{Efficiency comparison on Planar ($n=64$, $1\,\text{G}=10^9, 1\,\text{T}=10^{12}$).} For ESGD, we report network FLOPs (2 PC calls per step) alongside complete E2E FLOPs and RTX~4060 latency.}
\label{tab:efficiency}
\centering
\resizebox{\textwidth}{!}{%
\scriptsize
\setlength{\tabcolsep}{3.0pt}
\begin{tabular}{llccccc}
\toprule
Method & Generative Paradigm & Params & Train Epochs & FLOPs / Step & Total FLOPs (Steps) & E2E Latency / Graph \\
\midrule
SPECTRE & Spectral-conditioned GAN & 0.36M (Gen.) & 12,000 & 2.27G & 2.27G (1) & -- \\
DiGress & Discrete Diffusion & 8.89M & 100,000 & 5.29G & 5.29T (1000) & -- \\
DisCo & Continuous-Time Discrete & 4.49M & 50,000 & 2.68G & 134.1G (50) & -- \\
Cometh & Continuous-Time Discrete & 5.29M & 150,000 & 5.28G & 5.28T (1000) & -- \\
DeFoG & Discrete Flow Matching & 6.59M & 100,000 & 5.28G & 5.28T (1000) & -- \\
Local PPGN (1-shot) & Discrete Diffusion & 3.73M & steps-based & 30.23G & 7.74T (256) & -- \\
GGSD & Joint Spectral Diffusion & 20.09M & $\sim$500K batches & 0.92G & 92.09G (100) & -- \\
\midrule
\textbf{ESGD (ours, net only)} & Bounded-Spectrum Diffusion & \textbf{0.27M} & \textbf{1,000} & \textbf{69.1M} & \textbf{6.91G (100)} & -- \\
\textbf{ESGD (ours, full E2E)} & + \texttt{eigh} + $\bm{U}\diag(\bm{\Lambda}_t)\bm{U}^\top$ + Alg.~\ref{alg:recovery} & \textbf{0.27M} & \textbf{1,000} & \textbf{70.1M} & \textbf{7.01G (100)} & \textbf{17.3\,ms (16.3\,ms cached $\bm{U}$)} \\
\bottomrule
\end{tabular}%
}
\end{table}

Our third experiment audits E2E complexity and hardware latency to verify $\Order(n)$ diffusion inside cached frames overcoming transformer and $\Orth(n)$ manifold bottlenecks at negligible $\Order(n^3)$ matrix cost.
We count analytical FLOPs across PC calls, \texttt{eigh}, $\bm{U}\diag(\bm{\Lambda}_t)\bm{U}^\top$, and Algorithm~\ref{alg:recovery}, and time GPU and CPU generation on an RTX~4060 GPU against GAN, discrete diffusion, flow, and spectral baselines (Table~\ref{tab:efficiency}, Figure~\ref{fig:overview}c,d, Appendix~\ref{app:extended}).

Three compounding sources of parsimony emerge. Decoupling $\bm{U}$ avoids orthogonality maintenance and cuts parameters and training epochs well below discrete transformers and GGSD, stagewise accounting confirms minimal cost from $\bm{U}\diag(\bm{\Lambda}_t)\bm{U}^\top$ and Algorithm~\ref{alg:recovery} while cached frames remove sampling \texttt{eigh} (Figure~\ref{fig:overview}d), and matching bounded $\Order(1)$ eigenvalues to $\mathcal{N}(\bm{0}, \bm{I}_n)$ yields \texttt{Planar} convergence in fifty PC steps near SPECTRE's 1-shot FLOPs (Figure~\ref{fig:overview}c) with millisecond latency.

\subsection{Mechanistic Role of Empirical Eigenvector Frames}
\label{sec:exp-ablation}

\begin{figure}[!t]
  \centering
  \includegraphics[width=\textwidth]{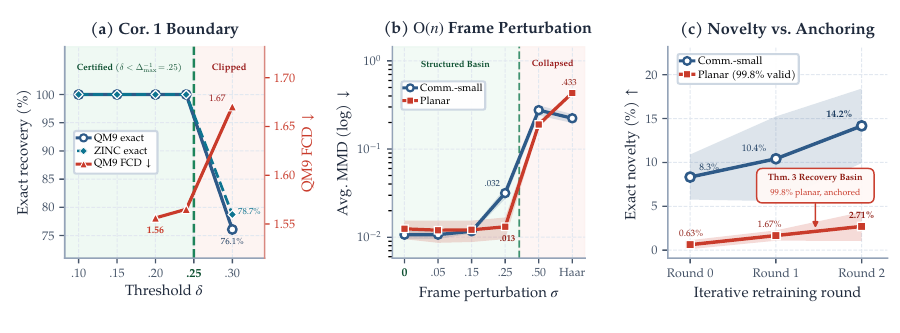}
  \caption{\textbf{Benefits and boundaries of spectral parsimony.}
  \textbf{(a)} Certified recovery plateau on $\delta \in (0, 0.25)$ and QM9 FCD.
  \textbf{(b)} $\Orth(n)$ frame perturbation $\widetilde{\bm{U}}_i = \exp(\sigma\bm{\Omega}_i)\bm{U}_i$ across $\sigma$ and $\mathrm{Haar}(\Orth(n))$ (3-seed mean $\pm 1$ standard deviation), showing a stability basin ($\sigma \le 0.15$) and novelty window ($\sigma = 0.25$).
  \textbf{(c)} Iterative retraining novelty (3-seed mean $\pm 1$ standard deviation) on \texttt{Community-small} and \texttt{Planar}.}
  \label{fig:climax}
\end{figure}

\begin{table}[!t]
\caption{\textbf{$\Orth(n)$ frame perturbation, Grassmannian coverage, and iterative retraining.} \emph{(a)} 3-seed mean MMD $\downarrow$ ($\sigma=0.25$ keeps $90\%$ \texttt{Planar} validity). \emph{(b)} Subspace match rate and median Grassmann distance $d_{\mathrm{G}}$ ($k=\min(\lfloor n/2\rfloor, 5)$). \emph{(c)} Retraining over seeds 42--44 (\% except Avg.\ MMD).}
\label{tab:ablation-all}
\centering
\resizebox{\textwidth}{!}{%
\scriptsize
\setlength{\tabcolsep}{2.3pt}
\begin{tabular}{lcc@{\hspace{7pt}}lccc@{\hspace{7pt}}cccccc}
\toprule
\multicolumn{3}{c}{\textbf{(a) $\Orth(n)$ Frame Perturbation}} & \multicolumn{4}{c}{\textbf{(b) Frame Subspace Coverage}} & \multicolumn{6}{c}{\textbf{(c) Iterative Retraining (3 Seeds)}} \\
\cmidrule(r){1-3}\cmidrule(lr){4-7}\cmidrule(l){8-13}
$\sigma$ / Frame & Comm. & Planar & Dataset & Match\% & $d_{\mathrm{G}}$ near. & $d_{\mathrm{G}}$ train & Rnd & Nov.\ orig.$\uparrow$ & Nov.\ curr.$\uparrow$ & Uniq.$\uparrow$ & Valid$\uparrow$ & Avg.\ MMD$\downarrow$ \\
\midrule
$\sigma=0$ (Train) & \textbf{0.011} & \textbf{0.012} & Comm. & 45.0 & 0.216 & 0.378 & \multicolumn{6}{c}{\textit{Community-small} ($12\le n\le 20$, 80 graphs/rnd)} \\
$\sigma=0.05$ & \textbf{0.011} & \textbf{0.012} & Planar & 0.0 & 2.519 & 2.735 & 0 & 8.3$\pm$3.2 & 8.3$\pm$3.2 & 40.4$\pm$3.2 & -- & .041$\pm$.015 \\
$\sigma=0.15$ & \underline{0.012} & \textbf{0.012} & Enzymes & 0.0 & 2.021 & 2.345 & 1 & 10.4$\pm$5.9 & 3.8$\pm$1.3 & 32.9$\pm$1.9 & -- & .042$\pm$.026 \\
$\sigma=0.25$ (nov.) & 0.032 & \underline{0.013} & SBM & 0.0 & 2.236 & 2.288 & 2 & \textbf{14.2$\pm$5.2} & 7.5$\pm$2.2 & 30.8$\pm$3.8 & -- & \textbf{.033$\pm$.004} \\
\cmidrule(l){8-13}
$\sigma=0.50$ & 0.276 & 0.190 & \multicolumn{4}{l}{\textit{0\% test-train frame match}} & \multicolumn{6}{c}{\textit{Planar} ($n=64$, 160 graphs/rnd)} \\
Haar $\Orth(n)$ & 0.223 & 0.433 & \multicolumn{4}{l}{\textit{on Planar, Enzymes, SBM}} & 0 & 0.6$\pm$0.5 & 0.6$\pm$0.5 & 64.8$\pm$0.8 & \textbf{100.0$\pm$0.0} & .015$\pm$.004 \\
\cmidrule(r){1-3}
\multicolumn{3}{l}{\textit{$\sigma\!=\!0.25$ nov.: 80\% / 24\%}} & \multicolumn{4}{l}{\textit{with top test MMD.}} & 1 & 1.7$\pm$0.6 & 0.6$\pm$0.5 & 48.5$\pm$0.6 & 99.8$\pm$0.3 & \textbf{.013$\pm$.003} \\
\multicolumn{3}{l}{\textit{($\delta \in [.01,.10]$ plateau holds)}} & & & & & 2 & \textbf{2.7$\pm$1.6} & 0.2$\pm$0.3 & 37.7$\pm$1.9 & 99.6$\pm$0.6 & .016$\pm$.002 \\
\bottomrule
\end{tabular}%
}
\end{table}

Three mechanistic audits dissect local manifold stability, subspace generalization, and topological creativity of empirical frames (Figure~\ref{fig:climax}b,c, Table~\ref{tab:ablation-all}, Appendix~\ref{app:extended}).

\paragraph{1. Local manifold stability and zero-shot novelty under \texorpdfstring{$\Orth(n)$}{O(n)} frame perturbations.}
Our first mechanistic audit applies continuous Lie algebra rotations on $\Orth(n)$ and a threshold sweep to test local frame sensitivity, novelty, and Theorem~\ref{thm:recovery}'s recovery basin.
Fixing trained networks on \texttt{Community-small} and \texttt{Planar}, we draw skew-symmetric tangent matrices $\bm{\Omega}_i \in \mathfrak{so}(n) = \{\bm{\Omega} \in \R^{n\times n} : \bm{\Omega}^\top = -\bm{\Omega}\}$ normalized to Frobenius norm $\|\bm{\Omega}_i\|_{\mathrm{F}} = (\sum_{u,v}\Omega_{i,uv}^2)^{1/2} = \sqrt{n}$, rotate active frames via $\widetilde{\bm{U}}_i = \exp(\sigma\bm{\Omega}_i)\bm{U}_i \in \Orth(n)$ across $\sigma$ up to isotropic $\mathrm{Haar}(\Orth(n))$, and sweep certified $\delta$ (Table~\ref{tab:ablation-all}a, Figure~\ref{fig:climax}b).
Three regimes emerge: (i) a flat \emph{stability basin} at small $\sigma$ with bounded shifts inside Theorem~\ref{thm:recovery}'s edge gap alongside an invariant $\delta$ plateau, (ii) a \emph{zero-shot novelty window} at moderate $\sigma$ producing abundant novel isomorphism classes at low MMD and high planarity directly at inference, and (iii) \emph{structural collapse} at large $\sigma$ and $\mathrm{Haar}(\Orth(n))$ confirming structured priors with a smooth manifold neighborhood.

\paragraph{2. Generalization across unseen spectral subspaces.}
Second, a Grassmannian subspace audit tests generalization across novel eigenspaces. Extracting top-$k$ subspaces from test and training graphs, we measure exact frame match rates and principal angle Grassmann distances $d_{\mathrm{G}}$ to nearest training neighbors alongside pairwise training distances (Table~\ref{tab:ablation-all}b).
On \texttt{Planar}, \texttt{Enzymes}, and \texttt{SBM}, test frames exhibit zero training overlap at distances matching intrinsic training diversity, yet ESGD matches each unseen distribution accurately (Tables~\ref{tab:generic1}--\ref{tab:generic2}), confirming expressive structural coverage.

\paragraph{3. Topological novelty and stabilization under iterative retraining.}
Third, an iterative retraining study tests graph novelty and geometric stability across generations. On \texttt{Community-small} and \texttt{Planar} Delaunay meshes, Round~$0$ trains on real graphs to sample a synthetic set, and Rounds~$1$--$2$ train fresh models solely on the prior round's synthetic graphs and frames, audited via the Cordella--Foggia--Sansone--Vento isomorphism test (VF2) \cite{cordella2004subgraph} and planarity (Table~\ref{tab:ablation-all}c, Figure~\ref{fig:climax}c).
Two mechanisms emerge: (i) \emph{monotonic novel topologies} as graphs nonisomorphic to all original training graphs grow each round at stable test MMD via eigenvalue trajectories crossing discrete thresholds, and (ii) \emph{intrinsic geometric stabilization} as flexible communities permit broad crossings whereas uniform planar triangulations anchor spectra inside Theorem~\ref{thm:recovery}'s basin to preserve connected planarity.

\section{Conclusion}
\label{sec:conclusion}

ESGD establishes parsimony as a unifying principle for continuous graph diffusion: decoupling cached frames in $\Orth(n)$ from $\Order(n)$ diffusion on bounded shifted SNL spectra, propagating features over sign and degeneracy invariant $\bm{S}_t = \bm{U}\diag(\bm{\Lambda}_t)\bm{U}^\top$, and inverting unweighted neighbor degrees, edges, and covalent bonds in closed form (Theorem~\ref{thm:recovery}, Corollary~\ref{cor:mol-recovery}) deliver high topological and chemical fidelity at millisecond latency.
Grassmannian audits, $\Orth(n)$ Lie algebra perturbations, and iterative retraining further demonstrate unseen eigenspace generalization, zero-shot novelty inside a certified basin, and planar mesh stabilization, motivating learned tangent flows on $\mathfrak{so}(n)$ and truncated top-$k$ frames for large graph generation.

\clearpage

\bibliography{reference}

\begin{thebibliography}{38}
\providecommand{\natexlab}[1]{#1}
\providecommand{\url}[1]{\texttt{#1}}
\expandafter\ifx\csname urlstyle\endcsname\relax
  \providecommand{\doi}[1]{doi: #1}\else
  \providecommand{\doi}{doi: \begingroup \urlstyle{rm}\Url}\fi

\bibitem[Irwin et~al.(2012)Irwin, Sterling, Mysinger, Bolstad, and Coleman]{irwin2012zinc}
John~J. Irwin, Teague Sterling, Michael~M. Mysinger, Erin~S. Bolstad, and Ryan~G. Coleman.
\newblock {ZINC}: A free tool to discover chemistry for biology.
\newblock \emph{Journal of Chemical Information and Modeling}, 52\penalty0 (7):\penalty0 1757--1768, 2012.

\bibitem[Brown et~al.(2019)Brown, Fiscato, Segler, and Vaucher]{brown2019guacamol}
Nathan Brown, Marco Fiscato, Marwin H.~S. Segler, and Alain~C. Vaucher.
\newblock {GuacaMol}: Benchmarking models for de novo molecular design.
\newblock \emph{Journal of Chemical Information and Modeling}, 59\penalty0 (3):\penalty0 1096--1108, 2019.

\bibitem[Polykovskiy et~al.(2020)Polykovskiy, Zhebrak, Sanchez-Lengeling, Golovanov, Tatanov, Belyaev, Kurbanov, Artamonov, Aladinskiy, Veselov, Kadurin, Johansson, Chen, Nikolenko, Aspuru-Guzik, and Zhavoronkov]{polykovskiy2020molecular}
Daniil Polykovskiy, Alexander Zhebrak, Benjamin Sanchez-Lengeling, Sergey Golovanov, Oktai Tatanov, Stanislav Belyaev, Rauf Kurbanov, Aleksey Artamonov, Vladimir Aladinskiy, Mark Veselov, Artur Kadurin, Simon Johansson, Hongming Chen, Sergey Nikolenko, Alan Aspuru-Guzik, and Alex Zhavoronkov.
\newblock Molecular sets ({MOSES}): A benchmarking platform for molecular generation models.
\newblock \emph{Frontiers in Pharmacology}, 11:\penalty0 565644, 2020.

\bibitem[Ma et~al.(2022)Ma, Tsao, and Shum]{ma2022principles}
Yi~Ma, Doris Tsao, and Heung-Yeung Shum.
\newblock On the principles of parsimony and self-consistency for the emergence of intelligence.
\newblock \emph{Frontiers of Information Technology \& Electronic Engineering}, 23\penalty0 (9):\penalty0 1298--1323, 2022.

\bibitem[Niu et~al.(2020)Niu, Song, Song, Zhao, Grover, and Ermon]{niu2020permutation}
Chenhao Niu, Yang Song, Jiaming Song, Shengjia Zhao, Aditya Grover, and Stefano Ermon.
\newblock Permutation invariant graph generation via score-based generative modeling.
\newblock In \emph{Proceedings of the Twenty Third International Conference on Artificial Intelligence and Statistics (AISTATS)}, volume 108, pages 4474--4484. PMLR, 2020.

\bibitem[Jo et~al.(2022)Jo, Lee, and Hwang]{jo2022score}
Jaehyeong Jo, Seul Lee, and Sung~Ju Hwang.
\newblock Score-based generative modeling of graphs via the system of stochastic differential equations.
\newblock In \emph{Proceedings of the 39th International Conference on Machine Learning (ICML)}, volume 162, pages 10362--10383. PMLR, 2022.

\bibitem[Vignac et~al.(2023)Vignac, Krawczuk, Siraudin, Wang, Cevher, and Frossard]{vignac2023digress}
Cl{\'e}ment Vignac, Igor Krawczuk, Antoine Siraudin, Bohan Wang, Volkan Cevher, and Pascal Frossard.
\newblock {DiGress}: Discrete denoising diffusion for graph generation.
\newblock In \emph{International Conference on Learning Representations (ICLR)}, 2023.

\bibitem[Chen et~al.(2023)Chen, He, Han, and Liu]{chen2023efficient}
Xiaohui Chen, Jiaxing He, Xu~Han, and Li-Ping Liu.
\newblock Efficient and degree-guided graph generation via discrete diffusion modeling.
\newblock In \emph{Proceedings of the 40th International Conference on Machine Learning (ICML)}, volume 202, pages 4585--4610. PMLR, 2023.

\bibitem[Xu et~al.(2024)Xu, Qiu, Chen, Chen, Fan, Pan, Zeng, Das, and Tong]{xu2024disco}
Zhe Xu, Ruizhong Qiu, Yuzhong Chen, Huiyuan Chen, Xiran Fan, Menghai Pan, Zhichen Zeng, Mahashweta Das, and Hanghang Tong.
\newblock Discrete-state continuous-time diffusion for graph generation.
\newblock In \emph{Advances in Neural Information Processing Systems (NeurIPS)}, volume~37, pages 79704--79740, 2024.

\bibitem[Siraudin et~al.(2025)Siraudin, Malliaros, and Morris]{siraudin2025cometh}
Antoine Siraudin, Fragkiskos~D. Malliaros, and Christopher Morris.
\newblock Cometh: A continuous-time discrete-state graph diffusion model.
\newblock \emph{Transactions on Machine Learning Research}, 2025.

\bibitem[Qin et~al.(2025)Qin, Madeira, Thanou, and Frossard]{qin2025defog}
Yiming Qin, Manuel Madeira, Dorina Thanou, and Pascal Frossard.
\newblock {DeFoG}: Discrete flow matching for graph generation.
\newblock In \emph{Proceedings of the 42nd International Conference on Machine Learning (ICML)}, volume 267, pages 50269--50326. PMLR, 2025.

\bibitem[Luo et~al.(2024)Luo, Mo, and Pan]{luo2024fast}
Tianze Luo, Zhanfeng Mo, and Sinno~Jialin Pan.
\newblock Fast graph generation via spectral diffusion.
\newblock \emph{IEEE Transactions on Pattern Analysis and Machine Intelligence}, 46\penalty0 (5):\penalty0 3496--3508, 2024.

\bibitem[Minello et~al.(2025)Minello, Bicciato, Rossi, Torsello, and Cosmo]{minello2025generating}
Giorgia Minello, Alessandro Bicciato, Luca Rossi, Andrea Torsello, and Luca Cosmo.
\newblock Generating graphs via spectral diffusion.
\newblock In \emph{International Conference on Learning Representations (ICLR)}, 2025.

\bibitem[You et~al.(2018)You, Ying, Ren, Hamilton, and Leskovec]{you2018graphrnn}
Jiaxuan You, Rex Ying, Xiang Ren, William~L. Hamilton, and Jure Leskovec.
\newblock {GraphRNN}: Generating realistic graphs with deep auto-regressive models.
\newblock In \emph{Proceedings of the 35th International Conference on Machine Learning (ICML)}, volume~80, pages 5708--5717. PMLR, 2018.

\bibitem[Liao et~al.(2019)Liao, Li, Song, Wang, Nash, Hamilton, Duvenaud, Urtasun, and Zemel]{liao2019efficient}
Renjie Liao, Yujia Li, Yang Song, Shenlong Wang, Charlie Nash, William~L. Hamilton, David Duvenaud, Raquel Urtasun, and Richard~S. Zemel.
\newblock Efficient graph generation with graph recurrent attention networks.
\newblock In \emph{Advances in Neural Information Processing Systems (NeurIPS)}, volume~32, pages 4257--4267, 2019.

\bibitem[Jang et~al.(2024)Jang, Lee, and Ahn]{jang2024simple}
Yunhui Jang, Seul Lee, and Sungsoo Ahn.
\newblock A simple and scalable representation for graph generation.
\newblock In \emph{International Conference on Learning Representations (ICLR)}, 2024.

\bibitem[Simonovsky and Komodakis(2018)]{simonovsky2018graphvae}
Martin Simonovsky and Nikos Komodakis.
\newblock {GraphVAE}: Towards generation of small graphs using variational autoencoders.
\newblock In \emph{International Conference on Artificial Neural Networks (ICANN)}, pages 412--422. Springer, 2018.

\bibitem[De~Cao and Kipf(2018)]{decao2018molgan}
Nicola De~Cao and Thomas Kipf.
\newblock {MolGAN}: An implicit generative model for small molecular graphs.
\newblock In \emph{ICML Workshop on Theoretical Foundations and Applications of Deep Generative Models}, 2018.

\bibitem[Bergmeister et~al.(2024)Bergmeister, Martinkus, Perraudin, and Wattenhofer]{bergmeister2024efficient}
Andreas Bergmeister, Karolis Martinkus, Nathana{\"e}l Perraudin, and Roger Wattenhofer.
\newblock Efficient and scalable graph generation through iterative local expansion.
\newblock In \emph{International Conference on Learning Representations (ICLR)}, 2024.

\bibitem[Ho et~al.(2020)Ho, Jain, and Abbeel]{ho2020denoising}
Jonathan Ho, Ajay Jain, and Pieter Abbeel.
\newblock Denoising diffusion probabilistic models.
\newblock In \emph{Advances in Neural Information Processing Systems (NeurIPS)}, volume~33, pages 6840--6851, 2020.

\bibitem[Song et~al.(2021{\natexlab{a}})Song, Meng, and Ermon]{song2021ddim}
Jiaming Song, Chenlin Meng, and Stefano Ermon.
\newblock Denoising diffusion implicit models.
\newblock In \emph{International Conference on Learning Representations (ICLR)}, 2021{\natexlab{a}}.

\bibitem[Song et~al.(2021{\natexlab{b}})Song, Sohl-Dickstein, Kingma, Kumar, Ermon, and Poole]{song2021score}
Yang Song, Jascha Sohl-Dickstein, Diederik~P. Kingma, Abhishek Kumar, Stefano Ermon, and Ben Poole.
\newblock Score-based generative modeling through stochastic differential equations.
\newblock In \emph{International Conference on Learning Representations (ICLR)}, 2021{\natexlab{b}}.

\bibitem[Rombach et~al.(2022)Rombach, Blattmann, Lorenz, Esser, and Ommer]{rombach2022high}
Robin Rombach, Andreas Blattmann, Dominik Lorenz, Patrick Esser, and Bj{\"o}rn Ommer.
\newblock High-resolution image synthesis with latent diffusion models.
\newblock In \emph{Proceedings of the IEEE/CVF Conference on Computer Vision and Pattern Recognition (CVPR)}, pages 10684--10695, 2022.

\bibitem[Lipman et~al.(2023)Lipman, Chen, Ben-Hamu, Nickel, and Le]{lipman2023flow}
Yaron Lipman, Ricky T.~Q. Chen, Heli Ben-Hamu, Maximilian Nickel, and Matt Le.
\newblock Flow matching for generative modeling.
\newblock In \emph{International Conference on Learning Representations (ICLR)}, 2023.

\bibitem[Liu et~al.(2023)Liu, Gong, and Liu]{liu2023flow}
Xingchao Liu, Chengyue Gong, and Qiang Liu.
\newblock Flow straight and fast: Learning to generate and transfer data with rectified flow.
\newblock In \emph{International Conference on Learning Representations (ICLR)}, 2023.

\bibitem[Guth et~al.(2022)Guth, Coste, De~Bortoli, and Mallat]{guth2022wavelet}
Florentin Guth, Simon Coste, Valentin De~Bortoli, and St{\'e}phane Mallat.
\newblock Wavelet score-based generative modeling.
\newblock In \emph{Advances in Neural Information Processing Systems (NeurIPS)}, volume~35, pages 478--491, 2022.

\bibitem[Wen et~al.(2024)Wen, Tang, Ouyang, Shen, Yang, Zhu, Chen, and Wei]{wen2024hyperbolic}
Lingfeng Wen, Xuan Tang, Mingjie Ouyang, Xiangxiang Shen, Jian Yang, Daxin Zhu, Mingsong Chen, and Xian Wei.
\newblock Hyperbolic graph diffusion model.
\newblock \emph{Proceedings of the AAAI Conference on Artificial Intelligence}, 38\penalty0 (14):\penalty0 15823--15831, 2024.

\bibitem[Eijkelboom et~al.(2024)Eijkelboom, Bartosh, Naesseth, Welling, and van~de Meent]{eijkelboom2024variational}
Floor Eijkelboom, Grigory Bartosh, Christian~A. Naesseth, Max Welling, and Jan-Willem van~de Meent.
\newblock Variational flow matching for graph generation.
\newblock In \emph{Advances in Neural Information Processing Systems (NeurIPS)}, volume~37, pages 11735--11764, 2024.

\bibitem[Martinkus et~al.(2022)Martinkus, Loukas, Perraudin, and Wattenhofer]{martinkus2022spectre}
Karolis Martinkus, Andreas Loukas, Nathana{\"e}l Perraudin, and Roger Wattenhofer.
\newblock {SPECTRE}: Spectral conditioning helps to overcome the expressivity limits of one-shot graph generators.
\newblock In \emph{Proceedings of the 39th International Conference on Machine Learning (ICML)}, volume 162, pages 15159--15179. PMLR, 2022.

\bibitem[Kipf and Welling(2017)]{kipf2017semi}
Thomas~N. Kipf and Max Welling.
\newblock Semi-supervised classification with graph convolutional networks.
\newblock In \emph{International Conference on Learning Representations (ICLR)}, 2017.

\bibitem[Efron(2011)]{efron2011tweedie}
Bradley Efron.
\newblock Tweedie's formula and selection bias.
\newblock \emph{Journal of the American Statistical Association}, 106\penalty0 (496):\penalty0 1602--1614, 2011.

\bibitem[Popoviciu(1935)]{popoviciu1935equations}
Tiberiu Popoviciu.
\newblock Sur les {\'e}quations alg{\'e}briques ayant toutes leurs racines r{\'e}elles.
\newblock \emph{Mathematica (Cluj)}, 9:\penalty0 129--145, 1935.

\bibitem[Ramakrishnan et~al.(2014)Ramakrishnan, Dral, Rupp, and von Lilienfeld]{ramakrishnan2014quantum}
Raghunathan Ramakrishnan, Pavlo~O. Dral, Matthias Rupp, and O.~Anatole von Lilienfeld.
\newblock Quantum chemistry structures and properties of 134 kilo molecules.
\newblock \emph{Scientific Data}, 1\penalty0 (1):\penalty0 140022, 2014.

\bibitem[Preuer et~al.(2018)Preuer, Renz, Unterthiner, Hochreiter, and Klambauer]{preuer2018frechet}
Kristina Preuer, Philipp Renz, Thomas Unterthiner, Sepp Hochreiter, and G{\"u}nter Klambauer.
\newblock Fr{\'e}chet {ChemNet} distance: A metric for generative models for molecules in drug discovery.
\newblock \emph{Journal of Chemical Information and Modeling}, 58\penalty0 (9):\penalty0 1736--1741, 2018.

\bibitem[Costa and De~Grave(2010)]{costa2010fast}
Fabrizio Costa and Kurt De~Grave.
\newblock Fast neighborhood subgraph pairwise distance kernel.
\newblock In \emph{Proceedings of the 27th International Conference on Machine Learning (ICML)}, pages 255--262, 2010.

\bibitem[Cordella et~al.(2004)Cordella, Foggia, Sansone, and Vento]{cordella2004subgraph}
Luigi~P. Cordella, Pasquale Foggia, Carlo Sansone, and Mario Vento.
\newblock A (sub)graph isomorphism algorithm for matching large graphs.
\newblock \emph{IEEE Transactions on Pattern Analysis and Machine Intelligence}, 26\penalty0 (10):\penalty0 1367--1372, 2004.

\bibitem[Cover and Thomas(2006)]{cover2006elements}
Thomas~M. Cover and Joy~A. Thomas.
\newblock \emph{Elements of Information Theory}.
\newblock Wiley-Interscience, 2nd edition, 2006.

\bibitem[Ho{\v{c}}evar and Dem{\v{s}}ar(2014)]{hocevar2014combinatorial}
Toma{\v{z}} Ho{\v{c}}evar and Janez Dem{\v{s}}ar.
\newblock A combinatorial approach to graphlet counting.
\newblock \emph{Bioinformatics}, 30\penalty0 (4):\penalty0 559--565, 2014.

\end{thebibliography}

\newpage
\appendix

\section{Complete Mathematical Proofs}
\label{app:proofs}

Throughout the appendix, we retain the notation of the main paper: for an undirected loopless graph $G = (\bm{X}_0, \bm{A}_0)$ with neighbor degree matrix $\bm{D} = \diag(d_1, \dots, d_n)$ defined by $d_i = |\{j : (\bm{A}_0)_{ij} > 0\}|$ (coinciding with standard vertex degree on unweighted graphs in Section~\ref{sec:prelim} and unweighted neighbor count on multi-bond molecules in Section~\ref{sec:method-mol}, with $D_{ii}^{-1/2} = 0$ on isolated padding vertices), the shifted SNL is $\bm{S} = -\bm{D}^{-1/2}\bm{A}_0\bm{D}^{-1/2}$.

\subsection{Proof of Proposition~\ref{prop:perm} (Vertex Permutation Invariance)}

\begin{lemma}[Diagonal conjugation under permutation]
\label{lem:diag-perm}
For any permutation matrix $\bm{P} \in \{0,1\}^{n\times n}$ and vector $\bm{z} \in \R^n$, $\diag(\bm{P}\bm{z}) = \bm{P}\diag(\bm{z})\bm{P}^\top$.
\end{lemma}

\begin{proof}
Let $\sigma : \{1,\dots,n\} \to \{1,\dots,n\}$ be the bijection associated with $\bm{P}$ such that $P_{i,\sigma(i)} = 1$ and $P_{ij} = 0$ for $j \neq \sigma(i)$, with $\bm{P}^\top = \bm{P}^{-1}$.
Then $(\bm{P}\bm{z})_i = \sum_{j=1}^n P_{ij} z_j = z_{\sigma(i)}$.
Meanwhile,
\[
(\bm{P}\diag(\bm{z})\bm{P}^\top)_{ij}
= \sum_{k=1}^n \sum_{\ell=1}^n P_{ik} z_k \delta_{k\ell} (\bm{P}^\top)_{\ell j}
= \sum_{k=1}^n P_{ik} z_k P_{jk}.
\]
Because $\sigma$ is a bijection, $P_{ik}P_{jk}$ is nonzero solely at $k = \sigma(i) = \sigma(j)$, vanishing for $i \neq j$ and equaling $z_{\sigma(i)}$ for $i = j$. Thus $\bm{P}\diag(\bm{z})\bm{P}^\top = \diag(\bm{P}\bm{z})$.
\end{proof}

\begin{lemma}[Density transformation under vertex permutation]
\label{lem:density-perm}
If $(\bm{X}'_t, \bm{\Lambda}'_t) \stackrel{d}{=} (\bm{P}\bm{X}_t, \bm{\Lambda}_t)$ has joint density $p_t^{(\bm{P})}(\bm{x}, \bm{\lambda})$ while $(\bm{X}_t, \bm{\Lambda}_t)$ has joint density $p_t(\bm{x}, \bm{\lambda})$, then $p_t^{(\bm{P})}(\bm{x}, \bm{\lambda}) = p_t(\bm{P}^\top \bm{x}, \bm{\lambda})$ almost everywhere.
\end{lemma}

\begin{proof}
For any measurable sets $B \subset \R^{n\times F}$ and $C \subset \R^n$,
\[
\int_C \!\int_B p_t^{(\bm{P})}(\bm{x}, \bm{\lambda})\,\mathrm{d}\bm{x}\,\mathrm{d}\bm{\lambda}
= \Prob(\bm{P}\bm{X}_t \in B, \bm{\Lambda}_t \in C)
= \Prob(\bm{X}_t \in \bm{P}^\top B, \bm{\Lambda}_t \in C)
= \int_C \!\int_{\bm{P}^\top B} \! p_t(\bm{u}, \bm{\lambda})\,\mathrm{d}\bm{u}\,\mathrm{d}\bm{\lambda}.
\]
Applying the orthogonal change of variables $\bm{u} = \bm{P}^\top \bm{x}$ ($|\det \bm{P}| = 1$ on each feature column) turns the inner integral into $\int_B p_t(\bm{P}^\top\bm{x}, \bm{\lambda})\,\mathrm{d}\bm{x}$, establishing $p_t^{(\bm{P})}(\bm{x}, \bm{\lambda}) = p_t(\bm{P}^\top\bm{x}, \bm{\lambda})$ a.e.
\end{proof}

\begin{proof}[Proof of Proposition~\ref{prop:perm}]
\textbf{(1) Operator similarity.}
Let $\bm{B}_0$ denote the binary indicator matrix $(\bm{B}_0)_{ij} = \mathbf{1}[(\bm{A}_0)_{ij} > 0]$.
Under $\bm{A}'_0 = \bm{P}\bm{A}_0\bm{P}^\top$, we have $\bm{B}'_0 = \bm{P}\bm{B}_0\bm{P}^\top$ and $\bm{B}'_0 \bm{1} = \bm{P}\bm{B}_0(\bm{P}^\top\bm{1}) = \bm{P}(\bm{B}_0\bm{1})$.
By Lemma~\ref{lem:diag-perm}, $\bm{D}' = \diag(\bm{B}'_0\bm{1}) = \bm{P}\bm{D}\bm{P}^\top$, and for invertible $\bm{D}$ (or using the Moore--Penrose pseudoinverse $(\bm{D}^\dagger)^{1/2}$ on zero-degree padding coordinates), $(\bm{D}')^{-1/2} = \bm{P}\bm{D}^{-1/2}\bm{P}^\top$.
Hence
\[
\bm{S}' = -(\bm{D}')^{-1/2}\bm{A}'_0(\bm{D}')^{-1/2}
= -(\bm{P}\bm{D}^{-1/2}\bm{P}^\top)(\bm{P}\bm{A}_0\bm{P}^\top)(\bm{P}\bm{D}^{-1/2}\bm{P}^\top)
= \bm{P}\bm{S}\bm{P}^\top.
\]
Consequently, $\bm{S}$ and $\bm{S}'$ share identical ordered eigenvalues $\bm{\Lambda}'_0 = \bm{\Lambda}_0$, with transformed eigenvector frame $\bm{U}' = \bm{P}\bm{U}$ (up to column sign flips and eigenspace rotations, canceling identically in $\bm{S}'_t = \bm{U}'\diag(\bm{\Lambda}_t)(\bm{U}')^\top = \bm{P}\bm{S}_t\bm{P}^\top$).

\textbf{(2) Equivariance and invariance of score networks.}
For any dense GCN layer $\Phi(\bm{H}, \bm{S}_t) = \tanh(\bm{S}_t \bm{H}\bm{W} + \bm{1}\bm{b}^\top)$ applied row-wise, substituting $\bm{H}' = \bm{P}\bm{H}$ and $\bm{S}'_t = \bm{P}\bm{S}_t\bm{P}^\top$ gives
\[
\Phi(\bm{P}\bm{H}, \bm{P}\bm{S}_t\bm{P}^\top)
= \tanh(\bm{P}\bm{S}_t\bm{P}^\top\bm{P}\bm{H}\bm{W} + \bm{P}\bm{1}\bm{b}^\top)
= \bm{P}\tanh(\bm{S}_t\bm{H}\bm{W} + \bm{1}\bm{b}^\top)
= \bm{P}\Phi(\bm{H}, \bm{S}_t).
\]
{\sloppy Stacking $L$ such layers and applying row-wise MLPs preserves $\bm{P}$-equivariance for $\bm{s}_{\bm{\theta}}(\bm{P}\bm{X}_t, \bm{P}\bm{S}_t\bm{P}^\top, t) = \bm{P}\bm{s}_{\bm{\theta}}(\bm{X}_t, \bm{S}_t, t)$, while mean pooling $\frac{1}{n}\bm{1}_n^\top (\bm{P}\bm{Y}_\Lambda) = \frac{1}{n}\bm{1}_n^\top \bm{Y}_\Lambda$ makes $\bm{s}_{\bm{\phi}}(\bm{P}\bm{X}_t, \bm{P}\bm{S}_t\bm{P}^\top, \bm{\Lambda}_t, t) = \bm{s}_{\bm{\phi}}(\bm{X}_t, \bm{S}_t, \bm{\Lambda}_t, t)$ strictly $\bm{P}$-invariant.\par}

\textbf{(3) Forward and reverse SDE equivariance and recovery.}
Because $\bm{P}$ is orthogonal, $\bm{W}_t^{X,\prime} := \bm{P}\bm{W}_t^X$ remains a standard Wiener process, so Equation~\ref{eq:coupled-sde} yields $(\bm{X}'_t, \bm{\Lambda}'_t) \stackrel{d}{=} (\bm{P}\bm{X}_t, \bm{\Lambda}_t)$.
By Lemma~\ref{lem:density-perm} and the chain rule, the true scores satisfy $\bm{s}_{X,t}^{(\bm{P})}(\bm{P}\bm{x}, \bm{\lambda}) = \bm{P}\bm{s}_{X,t}(\bm{x}, \bm{\lambda})$ and $\bm{s}_{\Lambda,t}^{(\bm{P})}(\bm{P}\bm{x}, \bm{\lambda}) = \bm{s}_{\Lambda,t}(\bm{x}, \bm{\lambda})$, matching the equivariance and invariance of $(\bm{s}_{\bm{\theta}}, \bm{s}_{\bm{\phi}})$.
Integrating the reverse SDE from isotropic Gaussian priors therefore yields $(\widehat{\bm{X}}'_0, \widehat{\bm{\Lambda}}'_0) \stackrel{d}{=} (\bm{P}\widehat{\bm{X}}_0, \widehat{\bm{\Lambda}}_0)$ and $\widehat{\bm{S}}' = \bm{P}\widehat{\bm{S}}\bm{P}^\top$.
Finally, entrywise thresholding and degree scaling in Algorithm~\ref{alg:recovery} commute with symmetric permutation conjugation, giving $\widehat{\bm{A}}' \stackrel{d}{=} \bm{P}\widehat{\bm{A}}\bm{P}^\top$.
\end{proof}

\subsection{Proof of Theorem~\ref{thm:energy} (Spectral Energy and Information Bound)}

\begin{proof}
For a connected unweighted graph ($A_{ij} \in \{0,1\}$), every eigenvalue $\lambda_k(\bm{S}) \in [-1, 1]$, so $\|\bm{z}_0\|_2^2 = \sum_{k=1}^n \lambda_k(\bm{S})^2 = \tr(\bm{S}^2) \le n$ (more precisely, $\tr(\bm{S}^2) = \sum_{(i,j)\in\mathcal{E}}\frac{2}{d_i d_j} \le \sum_{i=1}^n \sum_{j\in\mathcal{N}(i)}\frac{1}{d_i} = n$).
For the adjacency matrix $\bm{A}$, $\|\bm{z}_0\|_2^2 = \tr(\bm{A}^2) = \sum_{i=1}^n d_i = 2|\mathcal{E}| \le n\Delta_{\max}$.
Substituting both energy bounds into $\SNR(t) = \gamma_t \|\bm{z}_0\|_2^2 / n$ yields the first claim in Equation~\ref{eq:snr-mi}.

For the mutual information bound, write $\bm{Y} := \bm{z}_t = \sqrt{\bar{\alpha}_t}\bm{z}_0 + \bm{Z}$ with $\bm{Z} := \sigma_t\bm{\varepsilon} \sim \mathcal{N}(\bm{0}, \sigma_t^2 \bm{I}_n)$ independent of $\bm{z}_0$.
Then $\Cov(\bm{Y}) = \bar{\alpha}_t \bm{\Sigma}_0 + \sigma_t^2 \bm{I}_n$.
By translation invariance of differential entropy and the Gaussian maximum-entropy theorem \cite[Thm.~8.6.5]{cover2006elements},
\[
I(\bm{z}_0, \bm{z}_t) = h(\bm{Y}) - h(\bm{Z})
\le \frac{1}{2}\log\frac{\det(\bar{\alpha}_t \bm{\Sigma}_0 + \sigma_t^2\bm{I}_n)}{\det(\sigma_t^2\bm{I}_n)}
= \frac{1}{2}\log\det(\bm{I}_n + \gamma_t\bm{\Sigma}_0).
\]
Since $\gamma_t \bm{\Sigma}_0 \succeq \bm{0}$ and $\log(1 + u) \le u$ for all $u \ge 0$, $\log\det(\bm{I}_n + \gamma_t\bm{\Sigma}_0) \le \tr(\gamma_t\bm{\Sigma}_0) = \gamma_t \E\|\bm{z}_0 - \E\bm{z}_0\|_2^2 \le \gamma_t \E\|\bm{z}_0\|_2^2$, completing the proof.
\end{proof}

\subsection{Proof of Theorem~\ref{thm:lipschitz} (Score Jacobian Regularity Bound)}

\begin{lemma}[Posterior mean gradient / Tweedie covariance identity \cite{efron2011tweedie}]
\label{lem:tweedie}
For $\bm{z}_t = \sqrt{\bar{\alpha}_t}\bm{z}_0 + \sigma_t\bm{\varepsilon}$ with $\bm{\varepsilon} \sim \mathcal{N}(\bm{0}, \bm{I}_n)$ independent of $\bm{z}_0$, let $\bm{m}(\bm{x}) := \E[\bm{z}_0 \mid \bm{z}_t = \bm{x}]$. Then
\[
\bm{s}(\bm{x}, t) = \nabla_{\bm{x}}\log p_t(\bm{x}) = \frac{\sqrt{\bar{\alpha}_t}\,\bm{m}(\bm{x}) - \bm{x}}{\sigma_t^2},
\qquad
\nabla_{\bm{x}}\bm{m}(\bm{x}) = \frac{\sqrt{\bar{\alpha}_t}}{\sigma_t^2}\Cov(\bm{z}_0 \mid \bm{z}_t = \bm{x}).
\]
\end{lemma}

\begin{proof}
Since $p(\bm{x} \mid \bm{z}_0) \propto \exp(-\|\bm{x} - \sqrt{\bar{\alpha}_t}\bm{z}_0\|_2^2 / (2\sigma_t^2))$, differentiating $p_t(\bm{x}) = \int p(\bm{x}\mid\bm{z}_0)\,\mathrm{d}P(\bm{z}_0)$ under the integral sign gives
\[
\nabla_{\bm{x}}p_t(\bm{x}) = \int -\frac{\bm{x} - \sqrt{\bar{\alpha}_t}\bm{z}_0}{\sigma_t^2}p(\bm{x}\mid\bm{z}_0)\,\mathrm{d}P(\bm{z}_0)
= p_t(\bm{x})\frac{\sqrt{\bar{\alpha}_t}\,\bm{m}(\bm{x}) - \bm{x}}{\sigma_t^2},
\]
yielding Tweedie's score formula.
Next, by Bayes' rule, $\nabla_{\bm{x}}\log p(\bm{z}_0 \mid \bm{x}) = -\sigma_t^{-2}(\bm{x} - \sqrt{\bar{\alpha}_t}\bm{z}_0) - \bm{s}(\bm{x}, t) = \frac{\sqrt{\bar{\alpha}_t}}{\sigma_t^2}(\bm{z}_0 - \bm{m}(\bm{x}))$.
Differentiating $\bm{m}(\bm{x}) = \int \bm{z}_0 p(\bm{z}_0 \mid \bm{x})\,\mathrm{d}\bm{z}_0$ with respect to $\bm{x}$ yields
\begin{align*}
\nabla_{\bm{x}}\bm{m}(\bm{x})
&= \E\big[\bm{z}_0 \nabla_{\bm{x}}^\top \log p(\bm{z}_0 \!\mid\! \bm{x}) \,\big|\, \bm{z}_t \!=\! \bm{x}\big]\\
&= \frac{\sqrt{\bar{\alpha}_t}}{\sigma_t^2}\E\big[\bm{z}_0(\bm{z}_0 - \bm{m}(\bm{x}))^\top \,\big|\, \bm{z}_t \!=\! \bm{x}\big]
= \frac{\sqrt{\bar{\alpha}_t}}{\sigma_t^2}\Cov(\bm{z}_0 \!\mid\! \bm{z}_t \!=\! \bm{x}). \qedhere
\end{align*}
\end{proof}

\begin{proof}[Proof of Theorem~\ref{thm:lipschitz}]
Differentiating Tweedie's score identity and substituting Lemma~\ref{lem:tweedie} gives
\[
\nabla_{\bm{x}}\bm{s}(\bm{x}, t) = \frac{\bar{\alpha}_t}{\sigma_t^4}\Cov(\bm{z}_0 \mid \bm{z}_t = \bm{x}) - \frac{1}{\sigma_t^2}\bm{I}_n.
\]
Because $\bm{z}_0 \in \mathcal{X}_\bullet$ almost surely, the posterior $\bm{z}_0 \mid \bm{z}_t = \bm{x}$ is supported inside $\mathcal{X}_\bullet$.
For any unit vector $\bm{u} \in \R^n$, the scalar projection $U = \bm{u}^\top \bm{z}_0$ lies in an interval of length at most $D_\bullet$ by Cauchy--Schwarz ($|\bm{u}^\top(\bm{y}-\bm{y}')| \le D_\bullet$), so Popoviciu's variance inequality \cite{popoviciu1935equations} implies $\operatorname{Var}(\bm{u}^\top \bm{z}_0 \mid \bm{z}_t = \bm{x}) \le D_\bullet^2 / 4$, hence $\|\Cov(\bm{z}_0 \mid \bm{z}_t = \bm{x})\|_{\mathrm{op}} \le D_\bullet^2 / 4$.
Applying the triangle inequality yields $\|\nabla_{\bm{x}}\bm{s}(\bm{x}, t)\|_{\mathrm{op}} \le \sigma_t^{-2} + \frac{\bar{\alpha}_t D_\bullet^2}{4\sigma_t^4}$.
Finally, by the triangle inequality and Theorem~\ref{thm:energy}, every $\bm{x}, \bm{y} \in \mathcal{X}_\bullet$ satisfies $\|\bm{x}-\bm{y}\|_2 \le 2\sup_{\bm{z}\in\mathcal{X}_\bullet}\|\bm{z}\|_2$, giving $D_{\bm{S}}^2 \le 4n$ and $D_{\bm{A}}^2 \le 4n\Delta_{\max}$.
\end{proof}

\subsection{Proofs of Theorem~\ref{thm:recovery} and Corollary~\ref{cor:mol-recovery} (Exact Discrete and Molecular Bond Recovery)}

\begin{proof}[Proof of Theorem~\ref{thm:recovery} and Corollary~\ref{cor:mol-recovery}]
Theorem~\ref{thm:recovery} is the special case $w_{\max} = 1$ of Corollary~\ref{cor:mol-recovery}, so we prove the general integer bond order result directly.
Let $A_{ij} \in \{0, 1, \dots, w_{\max}\}$ with $A_{ii}=0$, unweighted degree $d_i = |\{j : A_{ij}>0\}| \le \Delta_{\max}$, and $S_{ij} = -A_{ij}/\sqrt{d_i d_j}$ for $d_i, d_j > 0$ (and $0$ otherwise).

\textbf{(i) Bounded spectrum.}
For any vector $\bm{v} \in \R^n$, applying $2|v_i||v_j|/\sqrt{d_i d_j} \le v_i^2/d_i + v_j^2/d_j$ over undirected edges $(i,j)\in\mathcal{E}$ yields
\[
|\bm{v}^\top \bm{S}\bm{v}|
\le \sum_{(i,j)\in\mathcal{E}} \frac{2 A_{ij}}{\sqrt{d_i d_j}}|v_i||v_j|
\le w_{\max}\sum_{(i,j)\in\mathcal{E}}\left(\frac{v_i^2}{d_i} + \frac{v_j^2}{d_j}\right)
= w_{\max}\sum_{i:\, d_i > 0} d_i \cdot \frac{v_i^2}{d_i}
\le w_{\max}\|\bm{v}\|_2^2,
\]
hence $|\lambda_k(\bm{S})| \le w_{\max}$ for all $k = 1,\dots,n$ (in particular, $|\lambda_k(\bm{S})| \le 1$ for $w_{\max}=1$).

\textbf{(ii) Off-diagonal separation and noisy recovery.}
For every absent edge $(i,j)\notin\mathcal{E}$ ($i\neq j$), $S_{ij} = 0$.
For every active edge $(i,j)\in\mathcal{E}$, $A_{ij} \ge 1$ and $1 \le d_i, d_j \le \Delta_{\max}$ imply
\[
|S_{ij}| = \frac{A_{ij}}{\sqrt{d_i d_j}} \ge \frac{1}{\sqrt{\Delta_{\max}\cdot\Delta_{\max}}} = \Delta_{\max}^{-1}.
\]
Now let $\widehat{\bm{S}} = \bm{S} + \bm{E}$ with $\|\bm{E}\|_{\max} < \varepsilon < \frac{1}{2\Delta_{\max}}$ and fix any recovery threshold $\delta \in (\varepsilon, \Delta_{\max}^{-1} - \varepsilon)$ (a nonempty interval since $\varepsilon < \Delta_{\max}^{-1} - \varepsilon$).
For $(i,j)\notin\mathcal{E}$, $|\widehat{S}_{ij}| = |E_{ij}| < \varepsilon < \delta$, so $\widehat{B}_{ij} = 0$.
For $(i,j)\in\mathcal{E}$, $|\widehat{S}_{ij}| \ge |S_{ij}| - |E_{ij}| > \Delta_{\max}^{-1} - \varepsilon > \delta$, so $\widehat{B}_{ij} = 1$.
Thus Step~1 of Algorithm~\ref{alg:recovery} recovers both the exact binary support $\widehat{\bm{B}} = \mathbf{1}_{\mathcal{E}}$ and the exact unweighted degrees $d'_i = \sum_{j=1}^n \widehat{B}_{ij} = d_i$ ($\bm{D}' = \bm{D}$) for all $i$.
In Step~2, $\widetilde{A}_{ij} = 0 = A_{ij}$ for $(i,j)\notin\mathcal{E}$, while for $(i,j)\in\mathcal{E}$,
\begin{align*}
\widetilde{A}_{ij} &= -\widehat{S}_{ij}\sqrt{d'_i d'_j} = -(S_{ij} + E_{ij})\sqrt{d_i d_j} = A_{ij} - E_{ij}\sqrt{d_i d_j},\\
|\widetilde{A}_{ij} - A_{ij}| &= |E_{ij}|\sqrt{d_i d_j} < \varepsilon\Delta_{\max} < \tfrac{1}{2}.
\end{align*}
Therefore $\widetilde{A}_{ij} \in (A_{ij} - \frac{1}{2}, A_{ij} + \frac{1}{2})$ for every integer $A_{ij} \in \{0, 1, \dots, w_{\max}\}$, so Step~3 quantization at $0.5$ (generic graphs, $w_{\max}=1$) or $\{0.5, 1.5, \dots, w_{\max}-0.5\}$ (molecular graphs) recovers $\widehat{\bm{A}} = \bm{A}$ without error.
\end{proof}

\section{Architecture and Experimental Protocol Details}
\label{app:arch}

\begin{figure}[!htb]
  \centering
  \includegraphics[width=\textwidth]{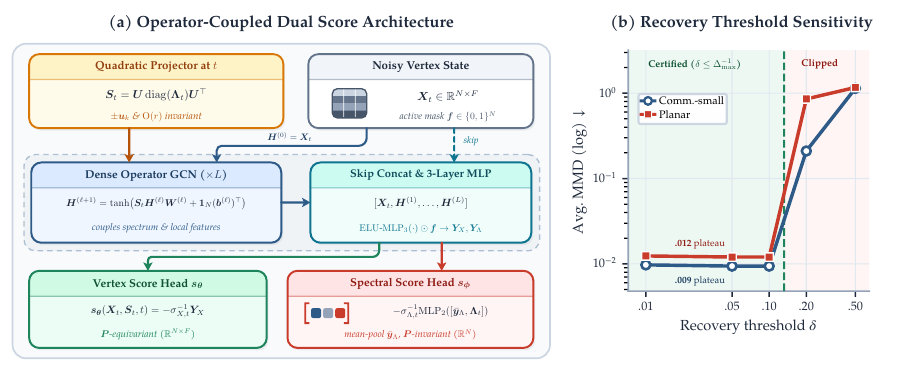}
  \caption{\textbf{Score network architecture and recovery threshold sensitivity.}
  \textbf{(a)} Operator-coupled dense GCN architecture on $\bm{S}_t = \bm{U}\diag(\bm{\Lambda}_t)\bm{U}^\top$ with residual skip readout, feeding the equivariant vertex score head $\bm{s}_{\bm{\theta}}$ and the mean-pooled invariant spectral score head $\bm{s}_{\bm{\phi}}$.
  \textbf{(b)} Recovery threshold sensitivity across $\delta \in \{0.01, 0.05, 0.10, 0.20, 0.50\}$ on \texttt{Community-small} and \texttt{Planar}, exhibiting an exact plateau across $\delta \le 0.10 < \Delta_{\max}^{-1}$.}
  \label{fig:app-arch}
\end{figure}

\paragraph{Coupled VP SDEs, score network parameterization, and padding mask.}
ESGD evolves vertex features and eigenvalues forward via coupled VP SDEs driven by independent standard Wiener processes $\bm{W}_t^X \in \R^{N\times F}$ and $\bm{W}_t^\Lambda \in \R^N$ under linear schedules $\beta_X(t)$ and $\beta_\Lambda(t)$:
\begin{equation}
\label{eq:coupled-sde}
\mathrm{d}\bm{X}_t = -\tfrac{1}{2}\beta_X(t)\bm{X}_t\,\mathrm{d}t + \sqrt{\beta_X(t)}\,\mathrm{d}\bm{W}_t^X,
\qquad
\mathrm{d}\bm{\Lambda}_t = -\tfrac{1}{2}\beta_\Lambda(t)\bm{\Lambda}_t\,\mathrm{d}t + \sqrt{\beta_\Lambda(t)}\,\mathrm{d}\bm{W}_t^\Lambda.
\end{equation}
Figure~\ref{fig:app-arch}a details the two score networks used in our implementation.
Both \texttt{ScoreNetworkX} ($\bm{s}_{\bm{\theta}}$, depth $L_X \in \{3,4,5,6\}$ depending on dataset) and \texttt{ScoreNetworkA\_eigen} ($\bm{s}_{\bm{\phi}}$, default GCN depth $L_\Lambda = 3$, hidden width $H \in \{16, 32\}$) apply $L$ layers of $\bm{H}^{(\ell+1)} = \tanh(\bm{S}_t \bm{H}^{(\ell)}\bm{W}^{(\ell)} + \bm{1}_N(\bm{b}^{(\ell)})^\top)$, concatenate $[\bm{X}_t, \bm{H}^{(1)}, \dots, \bm{H}^{(L)}] \in \R^{N\times (F + L H)}$, and project through a three layer exponential linear unit (ELU) MLP of hidden width $2(F + L H)$ to $F$ channels, masked to active vertices via $\bm{f} \in \{0,1\}^N$ to yield $\bm{s}_{\bm{\theta}}(\bm{X}_t, \bm{S}_t, t) = -\sigma_{X,t}^{-1}\bm{Y}_X$.
\texttt{ScoreNetworkA\_eigen} then averages active vertex embeddings $\bar{\bm{y}}_\Lambda = (\sum_i f_i \bm{Y}_{\Lambda,i})/(\sum_i f_i) \in \R^F$, concatenates $\bm{\Lambda}_t \in \R^N$, and passes $[\bar{\bm{y}}_\Lambda, \bm{\Lambda}_t] \in \R^{F+N}$ through a two layer ELU MLP of hidden width $2N$ to predict $\bm{s}_{\bm{\phi}}(\bm{X}_t, \bm{S}_t, \bm{\Lambda}_t, t) = -\sigma_{\Lambda,t}^{-1}\mathrm{MLP}_2([\bar{\bm{y}}_\Lambda, \bm{\Lambda}_t])$.
Both networks train jointly via denoising score matching \cite{song2021score,jo2022score} over $\bm{\varepsilon}_X \sim \mathcal{N}(\bm{0}, \bm{I})$ and $\bm{\varepsilon}_\Lambda \sim \mathcal{N}(\bm{0}, \bm{I}_N)$:
\begin{equation}
\label{eq:dsm-loss}
\min_{\bm{\theta},\bm{\phi}}\thickspace
\E_{t, (\bm{X}_0, \bm{\Lambda}_0, \bm{U}), \bm{\varepsilon}_X, \bm{\varepsilon}_\Lambda}
\!\left[
\big\|\sigma_{X,t}\bm{s}_{\bm{\theta}}(\bm{X}_t, \bm{S}_t, t) + \bm{\varepsilon}_X\big\|_2^2
+ \big\|\sigma_{\Lambda,t}\bm{s}_{\bm{\phi}}(\bm{X}_t, \bm{S}_t, \bm{\Lambda}_t, t) + \bm{\varepsilon}_\Lambda\big\|_2^2
\right].
\end{equation}
For padded graphs with $n = \sum_i f_i \le N$ active vertices, padded rows and columns contribute $N-n$ zero eigenvalues in the middle of the ascending spectrum. During forward perturbation and reverse PC updates, a binary spectral mask retains the first $\lfloor n/2 \rfloor$ and last $\lfloor n/2 \rfloor$ coordinates of $\bm{\Lambda}_t$.

\paragraph{Datasets, evaluation kernels, and sampling configurations.}
Table~\ref{tab:app-datasets} summarizes all eleven generic and molecular benchmarks, with large-scale drug-like suites GuacaMol \cite{brown2019guacamol} and MOSES \cite{polykovskiy2020molecular} following their official distribution-learning splits and evaluation protocols.
All generic datasets use an $80/20$ train/test split.
Following \citet{jo2022score}, \texttt{Community-small}, \texttt{Ego-small}, \texttt{Enzymes}, and \texttt{Grid} evaluate degree, clustering, and 4-vertex orbit counting algorithm (ORCA) \cite{hocevar2014combinatorial} MMD with Gaussian EMD kernels (following standard \citet{jo2022score} kernel bandwidths, including $\sigma=30$ on orbit counts).
Following \citet{qin2025defog} and \citet{bergmeister2024efficient}, \texttt{Planar}, \texttt{SBM}, and \texttt{Tree} use Gaussian TV kernels across degree, clustering, orbit, and standard SNL spectral MMD.
Reverse sampling uses an Euler--Maruyama predictor paired with $1$-step Langevin correction (with predictor-only updates already sufficing on compact \texttt{Ego-small} graphs), exponential moving average (EMA, decay $0.999$), default generic recovery threshold $\delta = 0.10$, and $10{,}000$ samples for all molecular benchmarks evaluated with FCD \cite{preuer2018frechet} and NSPDK MMD \cite{costa2010fast}.

\begin{table}[!htb]
\caption{\textbf{Dataset statistics across all eleven generic and molecular benchmarks.} $^\ast$Official distribution-learning benchmark statistics \cite{brown2019guacamol,vignac2023digress}.}
\label{tab:app-datasets}
\centering
\scriptsize
\setlength{\tabcolsep}{5.0pt}
\resizebox{\ifdim\width>\linewidth\linewidth\else\width\fi}{!}{%
\begin{tabular}{llccccc}
\toprule
Domain & Dataset & Total Graphs & $n$ Range & Vertex Degree Range & Max Bond Order ($w_{\max}$) & Max $\lambda_{\max}(\bm{A})$ \\
\midrule
\multirow{7}{*}{Generic} & Ego-small & 200 & $[4, 18]$ & $[1, 16]$ & 1 & 9.0360 \\
 & Community-small & 100 & $[12, 20]$ & $[1, 9]$ & 1 & 6.6145 \\
 & Enzymes & 587 & $[10, 125]$ & $[1, 9]$ & 1 & 5.3045 \\
 & Grid & 100 & $[100, 361]$ & $[1, 4]$ & 1 & 3.9454 \\
 & Planar & 200 & $64$ & $[2, 12]$ & 1 & 6.1230 \\
 & SBM & 200 & $[44, 187]$ & $[1, 23]$ & 1 & 14.1320 \\
 & Tree & 200 & $64$ & $[1, 8]$ & 1 & 3.0510 \\
\midrule
\multirow{4}{*}{Molecular} & QM9 & 133,885 & $[2, 9]$ & $[1, 4]$ & 3 & 3.8391 \\
 & ZINC250k & 249,455 & $[6, 38]$ & $[1, 4]$ & 3 & 3.6337 \\
 & GuacaMol$^\ast$ & 1,591,378 & $[2, 88]$ & $[1, 4]$ & 3 & -- \\
 & MOSES & 1,936,962 & $[8, 27]$ & $[1, 4]$ & 3 & 3.6102 \\
\bottomrule
\end{tabular}}
\end{table}

\section{Extended Experimental Results and Diagnostic Audits}
\label{app:extended}

\paragraph{Complete 9-checkpoint E2E runtime and FLOPs breakdown.}
Table~\ref{tab:app-e2e} reports the complete stagewise hardware latency and analytical FLOPs measured on one NVIDIA RTX~4060 GPU (\texttt{PyTorch 2.4.1+cu124}) across all seven generic benchmarks (including both the $50$-step \texttt{Planar} operating point of Figure~\ref{fig:overview}c and the $100$-step setting of Table~\ref{tab:efficiency}) and both released molecular checkpoints.
Caching the offline frame bank removes sampling \texttt{eigh} completely, reducing E2E latency across every benchmark (cutting latency by $32\%$--$43\%$ on larger graphs \texttt{Enzymes}, \texttt{SBM}, and \texttt{Grid}) while achieving $9.55\,\text{ms/graph}$ on $50$-step \texttt{Planar} and $2.65$--$9.39\,\text{ms/molecule}$ on QM9 and ZINC250k.

\begin{table}[!htb]
\caption{\textbf{E2E hardware latency and analytical FLOPs breakdown across all nine released checkpoints} (NVIDIA RTX~4060 GPU, generic datasets averaged over 3 runs, molecular datasets over 10,000 generated molecules). $^\dagger$Estimated from single-molecule CPU \texttt{eigh} latency times training split size.}
\label{tab:app-e2e}
\centering
\resizebox{\textwidth}{!}{%
\scriptsize
\setlength{\tabcolsep}{2.5pt}
\begin{tabular}{lcccccccccc}
\toprule
Dataset & Pad $N$ & Params & Steps & $N_{\mathrm{gen}}$ & Train \texttt{eigh} (s) & Sample \texttt{eigh} (ms/g) & Rev.\ SDE (ms/g) & Alg.~\ref{alg:recovery}+Graph (ms/g) & E2E Uncached / Cached (ms/g) & E2E FLOPs/g \\
\midrule
Community-small & 20 & 0.15M & 100 & 20 & 0.021 & 0.18 & 26.98 & 0.43 & 27.60 / 27.41 & 1.19G \\
Ego-small & 18 & 0.36M & 100 & 40 & 0.016 & 0.15 & 6.77 & 0.29 & 7.20 / 7.05 & 1.31G \\
Planar (50 steps) & 64 & 0.27M & 50 & 40 & 0.186 & 1.21 & 8.58 & 1.72 & 11.51 / 9.55 & 3.51G \\
Planar (100 steps) & 64 & 0.27M & 100 & 40 & 0.186 & 1.10 & 14.56 & 1.68 & 17.35 / 16.33 & 7.01G \\
Tree & 64 & 0.24M & 50 & 40 & 0.265 & 1.00 & 8.87 & 1.48 & 11.36 / 8.65 & 3.03G \\
Enzymes & 125 & 0.32M & 150 & 117 & 4.191 & 7.58 & 15.09 & 2.84 & 25.51 / 17.21 & 22.62G \\
SBM & 200 & 0.40M & 100 & 40 & 3.968 & 21.81 & 30.86 & 4.65 & 57.33 / 32.50 & 25.27G \\
Grid & 361 & 0.76M & 100 & 20 & 4.716 & 51.96 & 94.27 & 8.61 & 154.84 / 100.55 & 66.63G \\
\midrule
QM9 ($\delta=0.20$) & 9 & 0.05M & 1000 & 10,000 & 2.62$^\dagger$ & 0.16 & 2.27 & 0.38 & 2.80 / 2.65 & 1.71G \\
ZINC250k ($\delta=0.30$) & 38 & 0.05M & 1000 & 10,000 & 45.6$^\dagger$ & 0.65 & 8.50 & 0.89 & 10.04 / 9.39 & 7.24G \\
\bottomrule
\end{tabular}%
}
\end{table}

\paragraph{Molecular spectral audit and full MOSES metrics.}
Table~\ref{tab:app-mol-audit} summarizes our direct audit of $20{,}000$ kekulized QM9 and ZINC250k molecules alongside the complete 7-metric MOSES benchmark across all models in Table~\ref{tab:molecules} (adding Uniqueness, Filter pass rate, and Scaffold similarity).

\begin{table}[!htb]
\caption{\textbf{Molecular spectral/degeneracy audit (left) and complete 7-metric MOSES benchmark results (right).}}
\label{tab:app-mol-audit}
\centering
\scriptsize
\setlength{\tabcolsep}{2.8pt}
\resizebox{\ifdim\width>\linewidth\linewidth\else\width\fi}{!}{%
\begin{tabular}{lcc@{\hspace{10pt}}lccccccc}
\toprule
\multicolumn{3}{c}{\textbf{Spectral \& Degeneracy Audit (20k Mols)}} & \multicolumn{8}{c}{\textbf{Complete MOSES Benchmark}} \\
\cmidrule(r){1-3}\cmidrule(l){4-11}
Property & QM9 & ZINC250k & Method & Val.$\uparrow$ & Uniq.$\uparrow$ & Nov.$\uparrow$ & Filt.$\uparrow$ & FCD$\downarrow$ & SNN$\uparrow$ & Scaf.$\uparrow$ \\
\midrule
Max unweighted degree $\Delta_{\max}$ & 4 & 4 & DiGress & 85.7 & \textbf{100.0} & \underline{95.0} & 97.1 & \textbf{1.19} & 0.52 & 14.8 \\
Max $|\lambda_k(\bm{S})|$ ($\le w_{\max}=3$) & 3.000 & 2.211 & DisCo & 88.3 & \textbf{100.0} & \textbf{97.7} & 95.6 & 1.44 & 0.50 & 15.1 \\
Median $\rho(\bm{S})$ vs.\ $\rho(\bm{A})$ & 1.34 / 2.79 & 1.40 / 3.22 & Cometh & 90.5 & \underline{99.9} & 92.6 & \textbf{99.1} & \underline{1.27} & 0.54 & \textbf{16.0} \\
Min bond entry $\min_{\mathcal{E}}|S_{ij}|$ & 0.2500 & 0.2500 & DeFoG & \underline{92.8} & \underline{99.9} & 92.1 & \underline{98.9} & 1.95 & \underline{0.55} & 14.4 \\
Mols w/ degenerate $\lambda_k$ (\%) & 28.76\% & 56.41\% & \textbf{ESGD} & \textbf{94.6} & \underline{99.9} & 93.4 & \underline{98.9} & 1.92 & \textbf{0.58} & \underline{15.7} \\
Max degen./sign-flip error & $4.2\text{e-}15$ & $8.9\text{e-}15$ &  &  &  &  &  &  &  &  \\
\bottomrule
\end{tabular}}
\end{table}

\paragraph{Additional baselines, standard deviations, and sensitivity sweeps.}
Table~\ref{tab:app-ext-generic} provides additional classical and neural baselines (GraphRNN \cite{you2018graphrnn}, GRAN \cite{liao2019efficient}, EDGE \cite{chen2023efficient}, GDSS \cite{jo2022score}) on \texttt{Planar} and \texttt{SBM}, alongside ESGD's 5-run standard deviations across all seven generic benchmarks.
Table~\ref{tab:app-delta} reports the complete 3-seed per-metric values for the recovery threshold sweep ($\delta \in [0.01, 0.50]$), the $\Orth(n)$ Lie algebra frame perturbation study ($\widetilde{\bm{U}}_i = \exp(\sigma\bm{\Omega}_i)\bm{U}_i$), and the single-checkpoint \texttt{Planar} reverse-step sweep ($50$ to $1{,}000$ PC steps), confirming full accuracy saturation at $50$ PC steps ($3.51\text{G}$ E2E FLOPs, $9.55\,\text{ms/graph}$ cached) matching Figure~\ref{fig:overview}c.

\begin{table}[!htb]
\caption{\textbf{Additional baselines on Planar and SBM (left) and 5-run standard deviations of ESGD MMD metrics across all seven generic benchmarks (right).}}
\label{tab:app-ext-generic}
\centering
\resizebox{\textwidth}{!}{%
\scriptsize
\setlength{\tabcolsep}{2.5pt}
\begin{tabular}{lcccccccc@{\hspace{8pt}}lcccc}
\toprule
\multicolumn{9}{c}{\textbf{Additional Classical \& Diffusion Baselines}} & \multicolumn{5}{c}{\textbf{ESGD 5-Run Standard Deviations}} \\
\cmidrule(r){1-9}\cmidrule(l){10-14}
 & \multicolumn{4}{c}{Planar} & \multicolumn{4}{c}{SBM} & Dataset & Deg. & Clus. & Orbit & Spec. \\
\cmidrule(lr){2-5}\cmidrule(lr){6-9}\cmidrule(l){10-14}
Method & Deg. & Clus. & Orbit & Spec. & Deg. & Clus. & Orbit & Spec. & Enzymes & .0008 & .0041 & .0005 & .0032 \\
\cmidrule(r){1-9}
GraphRNN & .0049 & .2779 & 1.254 & .0459 & .0055 & .0584 & .0785 & .0065 & Community-small & .0011 & .0015 & .0001 & .0078 \\
GRAN & .0007 & .0426 & .0009 & .0075 & .0113 & .0553 & .0540 & .0054 & Ego-small & .0009 & .0033 & .0004 & .0112 \\
EDGE & .0761 & .3229 & .7737 & .0957 & .0279 & .1113 & .0854 & .0251 & Grid & .0000 & .0000 & .0000 & .0039 \\
GDSS & .2500 & .3930 & .5870 & -- & .4960 & .4560 & .7170 & -- & Planar & .0000 & .0036 & .0001 & .0009 \\
\textbf{ESGD} & \textbf{.0001} & \textbf{.0228} & \textbf{.0002} & \textbf{.0057} & \textbf{.0005} & \textbf{.0027} & \textbf{.0462} & \textbf{.0039} & SBM / Tree & .0001 / .0000 & .0009 / .0000 & .0098 / .0000 & .0010 / .0012 \\
\bottomrule
\end{tabular}%
}
\end{table}

\begin{table}[!t]
\caption{\textbf{3-seed per-metric recovery threshold sensitivity on Planar (left), $\Orth(n)$ frame perturbation on Community-small (center, with Planar 4-metric mean MMD $.012, .012, .012, .013, .190, .433$ and planarity $99.2\%, 100\%, 100\%, 90.0\%, 0.8\%, 0.0\%$ across $\sigma \in \{0, .05, .15, .25, .50\}$ and Haar $\Orth(n)$), and Planar reverse-step sweep (right).}}
\label{tab:app-delta}
\centering
\resizebox{\textwidth}{!}{%
\scriptsize
\setlength{\tabcolsep}{2.3pt}
\begin{tabular}{lcccc@{\hspace{7pt}}lcccc@{\hspace{7pt}}cccccc}
\toprule
\multicolumn{5}{c}{\textbf{Recovery Threshold $\delta$ Sweep}} & \multicolumn{5}{c}{\textbf{Per-Metric $\Orth(n)$ Frame Perturbation}} & \multicolumn{6}{c}{\textbf{Planar Step Sweep (3-Seed Mean)}} \\
\cmidrule(r){1-5}\cmidrule(lr){6-10}\cmidrule(l){11-16}
$\delta$ (Planar) & Deg. & Clus. & Orbit & Avg. & $\sigma$ / Frame & Deg. & Clus. & Orbit & Avg. & Steps & E2E FLOPs & Deg. & Clus. & Orbit & Avg. \\
\midrule
.01 & .0004 & \textbf{.037} & .002 & \textbf{.012} & $\sigma=0$ (Train) & \textbf{.014} & \textbf{.015} & \underline{.003} & \textbf{.011} & \textbf{50} & \textbf{3.51G} & \textbf{.0003} & \textbf{.037} & \textbf{.0012} & \textbf{.012} \\
.05 & \textbf{.0003} & \textbf{.037} & \textbf{.001} & \textbf{.012} & $\sigma=0.15$ & \underline{.015} & \underline{.017} & \textbf{.003} & \underline{.012} & 100 & 7.01G & \textbf{.0003} & \textbf{.037} & .0015 & \textbf{.012} \\
.10 (def.) & \textbf{.0003} & \textbf{.037} & \textbf{.001} & \textbf{.012} & $\sigma=0.25$ (80\% nov.) & .036 & .040 & .018 & .032 & 200 & 14.03G & \textbf{.0003} & \textbf{.037} & .0015 & \textbf{.012} \\
.20 & .6150 & .437 & 1.952 & .855 & $\sigma=0.50$ & .359 & .073 & .397 & .276 & 500 & 35.06G & \textbf{.0003} & \textbf{.037} & .0015 & \textbf{.012} \\
.50 & .7767 & 1.286 & 1.967 & 1.167 & Haar $\Orth(n)$ & .146 & .393 & .131 & .223 & 1000 & 70.12G & .0004 & .038 & .0019 & \textbf{.012} \\
\bottomrule
\end{tabular}%
}
\end{table}

\end{document}